\documentclass[10pt,twocolumn,letterpaper]{article}
\usepackage[pagenumbers]{cvpr}
\usepackage[T1]{fontenc}
\usepackage{amsmath,amssymb}
\usepackage{graphicx}
\usepackage{booktabs}
\usepackage{multirow}
\usepackage{pifont}
\usepackage{subcaption}
\usepackage{cuted}
\usepackage{xcolor}
\usepackage{xspace}
\usepackage{microtype}
\usepackage{url}
\definecolor{cvprblue}{rgb}{0.21,0.49,0.74}
\usepackage[breaklinks,colorlinks,allcolors=cvprblue]{hyperref}

\graphicspath{{figures/}}
\newcommand{\methodname}{PRIMA\xspace}
\newcommand{\smplx}{SMPL-X\xspace}

\definecolor{markgreen}{rgb}{0.13,0.55,0.13}
\definecolor{markred}{rgb}{0.72,0.15,0.12}
\newcommand{\cmark}{\textcolor{markgreen}{\ding{52}}}
\newcommand{\xmark}{\textcolor{markred}{\ding{56}}}
\definecolor{pymcolor}{rgb}{0.80,0.10,0.45}

\newcommand{\primatitle}{PRIMA: Plausible Human--Object--Scene Reconstruction with \\ Interaction-Guided Multi-modal Agents}
\title{\primatitle}
\newcommand{\primaequalnote}{%
  \begingroup
  \renewcommand{\thefootnote}{\fnsymbol{footnote}}%
  \footnotetext[1]{Equal contribution.}%
  \endgroup
}
\author{%
Yuxuan Xue\textsuperscript{1,*}\quad Pradyumna YM\textsuperscript{2,*}\quad Margaret Kostyrko\textsuperscript{1}\quad Shaofeng Yin\textsuperscript{1}\\
Kai Xu\textsuperscript{1}\quad Gerard Pons-Moll\textsuperscript{2,3}\quad Haiwen Feng\textsuperscript{1,4}\\[0.1em]
{\small\textsuperscript{1}Impossible Inc.\qquad\textsuperscript{2}University of T\"ubingen, T\"ubingen AI Center}\\
{\small\textsuperscript{3}Max Planck Institute for Informatics, Saarland Informatics Campus\qquad\textsuperscript{4}University of California, Berkeley}\\[0.1em]
{\small\url{https://yuxuan-xue.com/prima}}%
}
\hypersetup{pdfauthor={Yuxuan Xue, Pradyumna YM, Margaret Kostyrko, Shaofeng Yin, Kai Xu, Gerard Pons-Moll, Haiwen Feng}}

\hypersetup{
  pdftitle={PRIMA: Plausible Human-Object-Scene Reconstruction with Interaction-Guided Multi-modal Agents},
  pdfsubject={Single-image human-object-scene reconstruction},
  pdfkeywords={human-scene interaction, 3D reconstruction, multimodal agents, interaction scene graph}
}

\makeatletter
\patchcmd{\@maketitle}{\vskip .375in}{\vskip 0pt}{}{\errmessage{Preprint title spacing patch failed}}
\patchcmd{\@maketitle}{\vspace*{24pt}}{\vspace*{6pt}}{}{\errmessage{Preprint author spacing patch failed}}
\patchcmd{\@maketitle}{\vspace*{12pt}}{\vspace*{0pt}}{}{\errmessage{Preprint teaser spacing patch failed}}
\makeatother

\newcommand{\mainref}[1]{\cref{#1}}

\begin{document}
\raggedbottom
\twocolumn[{%
\renewcommand\twocolumn[1][]{#1}%
\maketitle
\begingroup
\centering
\includegraphics[width=0.96\textwidth]{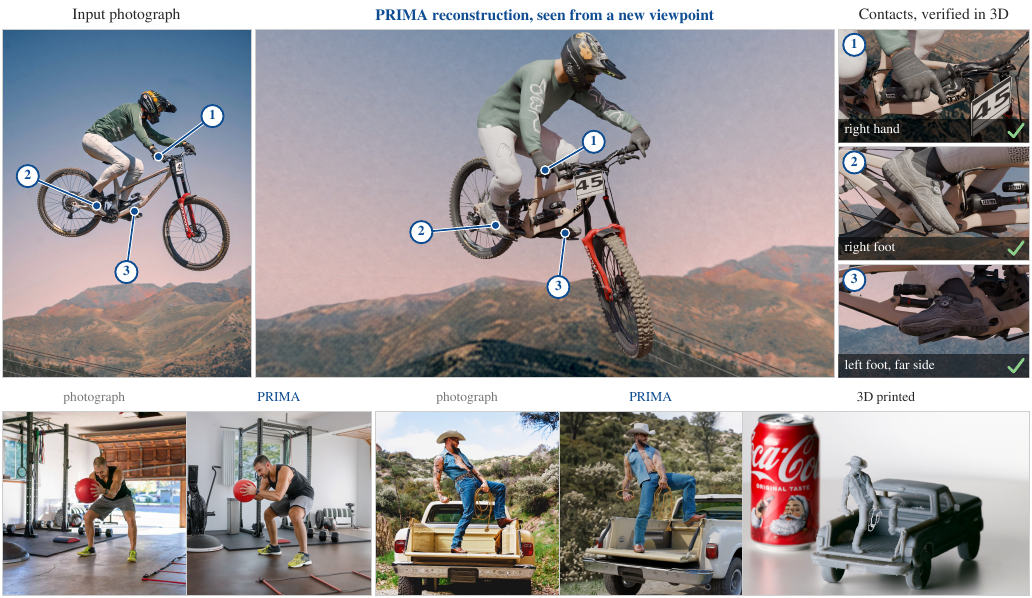}
\captionsetup{hypcap=false}
\captionof{figure}{\textbf{\methodname turns a single photograph into an editable holistic 3D scene that respects its interactions.}
From one photograph (top left), \methodname reconstructs an editable 3D scene, shown here from a new viewpoint (top middle), in which the person is in contact with what they use: the close-ups (top right) show both the right hand and feet on the bicycle, notably including the left foot on the far side, which the photograph doesn't present.
Two further scenes line the bottom, each as photograph and as reconstruction from a new viewpoint; the second is also shown as a 3D print of its reconstruction, beside a drinks can for scale.
}
\label{fig:teaser}
\par
\endgroup%
}]

\primaequalnote
\begin{abstract}
Reconstructing human activity from a single photograph requires understanding of both scene geometry and the interactions between people and their surroundings.
Due to monocular ambiguity, a reconstruction can agree with the source image while leaving a person floating above a seat or reaching past an object in depth. 
We introduce \textbf{PRIMA}, a system that reconstructs editable holistic 3D scenes with separate objects and articulated people, organized around an interaction scene graph. A multi-modal agent infers person--object relations, each identifying a target entity and regions of the human body surface. These relations provide a shared specification for geometric optimization, agentic editing, and candidate assessment. A contact solver proposes bounded body updates, while an editing agent addresses unresolved checks by revising people, objects, and scene appearance. Candidate scenes are assessed against fixed criteria using geometric contact measurements and system-rendered multi-view evidence. On PROX and HOI-M3,  \methodname achieves contact F1 scores of 0.44 and 0.66, representing relative improvement by 22\% and 50\% over strongest baselines. Comparisons from a shared initialization show complementary benefits from relation-driven contact optimization and agentic refinement. The resulting scenes support reposing, relighting, material editing, and composition across reconstructions, enabling diverse downstream applications.

\end{abstract}

\section{Introduction}
\label{sec:intro}

Reconstructing a person interacting with their surroundings requires recovering relationships that a photograph only partially reveals. A seated body must meet its supporting surface, and a hand must engage the object it holds. These interactions constrain the relative geometry of people and objects, yet a reconstruction can agree with the source image while violating them in depth: the person may float above a seat or reach past a handle when viewed from the side. Our goal is to reconstruct such photographs as editable 3D scenes, with separate objects and textured, re-posable people whose interactions remain plausible beyond the source viewpoint as in~\cref{fig:teaser}.

Single-image reconstruction is fundamentally underconstrained, particularly at contact regions, where the participating surfaces often occlude one another. Monocular depth provides an initial scene layout, but errors in relative depth, scale, and shape can leave substantial gaps or intersections between a person and the objects they use. Resolving these errors requires interaction priors together with the ability to revise both sides of an interaction. If a generated seat is too deep, moving the body alone may improve contact only by compromising its pose or image alignment; correcting the seat geometry offers another way to reconcile the reconstruction.

Existing methods provide complementary capabilities for this task. Human--scene reconstruction methods use articulated body models and contact or interpenetration objectives to fit people to scene geometry~\cite{hassan2019resolving, ym2025physic, ym2026graft}. Human--object reconstruction methods further exploit predicted contact to recover interacting bodies and objects~\cite{cseke2025pico, nam2024contho, xie2022chore, zhang2020phosa}. Meanwhile, agentic reconstruction systems use multi-modal models to inspect renders and revise scene programs, assets, and appearance~\cite{huang2026litereality, mazur2026agentstar, sun2026harmony, yin2026viga}. Bringing these capabilities together requires a shared specification of the interaction being reconstructed: geometric optimization needs explicit targets, an editing agent needs concrete repair tasks, and evaluation needs criteria for determining whether a revision resolved the interaction.

We introduce \textbf{\methodname}, a single-image reconstruction system organized around an interaction scene graph. A multi-modal large language model infers person--object contacts and object-support relations from the photograph. Each person--object contact identifies a target entity and regions of the SMPL-X~\cite{pavlakos2019expressive} body surface. Grounding these relations in the reconstructed scene makes them actionable: they supply targets for contact optimization, identify unresolved interactions for agentic editing, and define fixed criteria for assessing candidate scenes.

\methodname first constructs an initial scene containing a room, separate object meshes, and textured people registered to SMPL-X. A contact solver proposes bounded updates to body pose and translation. An editing agent then addresses unresolved checks using tools that can revise both people and scene assets, including object geometry, placement, materials, and lighting. Candidate scenes are assessed through geometric contact measurements and a separate review call using system-rendered multi-view evidence. The same interaction specification thus connects semantic inference, geometric optimization, and scene revision throughout refinement.

We evaluate \methodname on PROX~\cite{hassan2019resolving}, HOI-M3~\cite{zhang2024hoim3}, and in-the-wild photographs. It achieves contact F1 scores of 0.44 on PROX and 0.66 on HOI-M3, compared with 0.36 and 0.44 for the strongest respective baselines. Comparisons from a shared initialization show complementary benefits from relation-driven contact optimization and agentic refinement. The resulting scenes also support reposing, relighting, material editing, and composition across reconstructions as shown in~\cref{fig:teaser} bottom. In summary, our contributions are:
\begin{itemize}
    \item \textbf{An interaction-grounded reconstruction formulation} in which inferred person--object relations provide geometric targets and assessment criteria shared by optimization, agentic editing, and review.
    \item \textbf{PRIMA, a holistic human-scene reconstruction system} that combines bounded body optimization with agent-directed revision of objects and scene geometry, producing fully editable scenes with separate objects and textured, re-posable people.
\end{itemize}

\begin{figure*}[t]
\centering
\includegraphics[width=\textwidth]{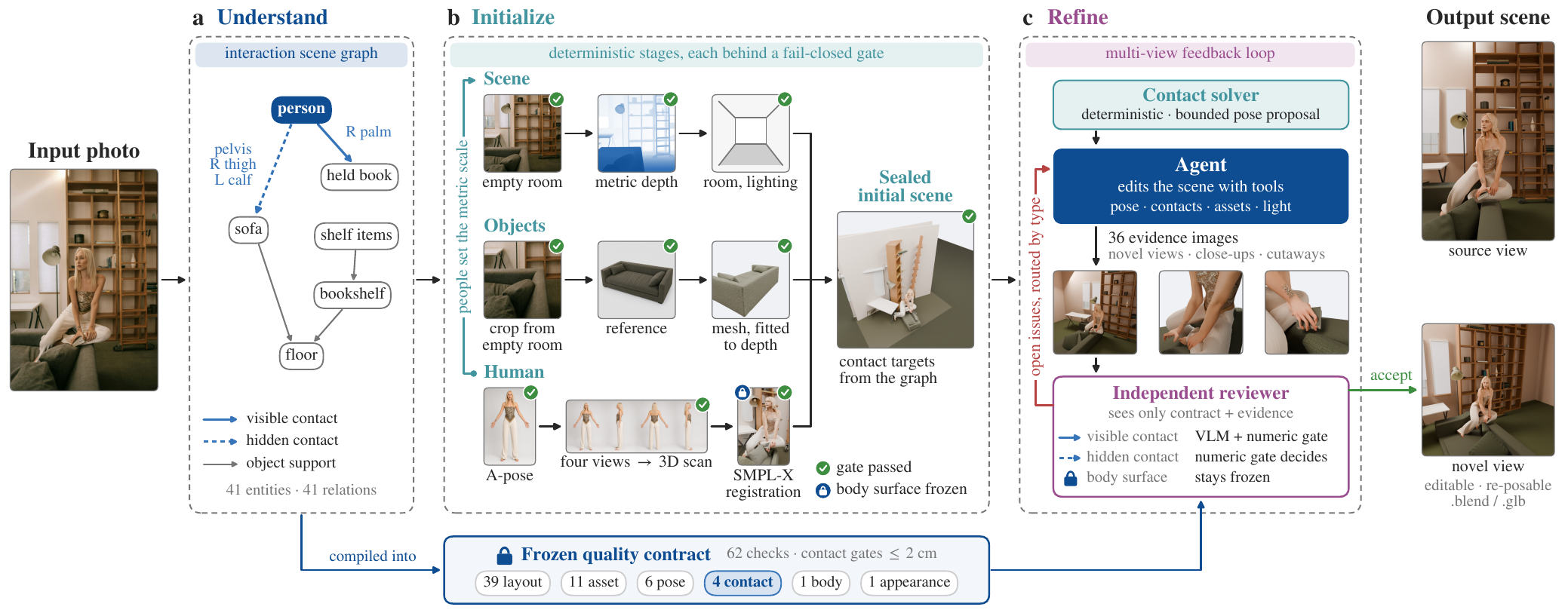}
\caption{\textbf{Interaction-guided reconstruction with \methodname.} \textbf{(a)}~A multi-modal agent writes the interactions of the photograph as an interaction scene graph, in which each contact names the regions of the body that touch an object. \textbf{(b)}~A fixed sequence of stages builds the initial scene, with an empty room, separate objects, and people registered to \smplx. \textbf{(c)}~The graph then serves as the interface for refinement: it gives a contact solver its targets, an agent that edits the scene its task, and a reviewer its criteria, which are compiled into a contract before refinement and judged on renders from several viewpoints. Open checks return to the agent until all checks pass or the budget is spent.}
\label{fig:overview}
\end{figure*}

\section{Related Work}
\label{sec:related}
\paragraph{Human--Scene Interaction Reconstruction.}
PROX~\citep{hassan2019resolving} fits a body to a scanned scene with contact and interpenetration terms, and later methods estimate the objects as well~\citep{weng2021holistic,yi2022humanaware} or draw on video and additional sensors~\citep{liu2026josh,chen2026human3r,wang2026embodmocap}, among them event cameras~\citep{xue2022event,xue2024elnr,xue2026controlevents}.
From a single image, PhySIC~\citep{ym2025physic} optimizes a body and the scale of an estimated scene under similar terms, and GRAFT~\citep{ym2026graft} replaces this optimization with a learned refiner.
These methods provide the right building blocks, a body model with contact and interpenetration terms, but apply them generically: nothing states which object a person in a given photograph uses, or how they do so.
The scene is therefore at most moved or rescaled, never reshaped, and the result cannot be verified against the interaction that the photograph presents.

\methodname builds on these blocks and makes the interaction explicit.
Per photograph, a vision-language model delineates what body regions touch which objects and how. Then reconstruction is revised wherever the specified contact is not yet met, such that the scene can be altered alongside the body, for instance by adjusting a seat that was estimated too deep.

\paragraph{Human--Object Contact Reasoning.}
A related line of work predicts where a body touches an object and uses the prediction to reconstruct the two together~\citep{zhang2020phosa,xie2022chore,nam2024contho,cseke2025pico}.
InteractVLM~\citep{dwivedi2025interactvlm} obtains this contact from a fine-tuned vision-language model, and \citet{subramanian2025poseprior} show that a multi-modal model without fine-tuning can describe the contact between two people or between parts of one body, which they convert into losses for pose optimization.
In these methods the predicted contact is an input to reconstruction and is not checked afterwards on the result.
In contrast, we treat interactions as a specification for the whole scene: our relations are written by a vision-language model, that is likewise used without fine-tuning, and they cover every person and object in the scene. Each relation between a person and an object becomes a geometric test that the final scene is to pass. Where the test fails, the scene and body are to be revised.

\paragraph{Agentic Reconstruction.}
Multi-modal agents provide two components that the methods above lack: knowledge of how people use objects, learned from far more data than any interaction dataset holds~\citep{xue2025hoiblender}, and the ability to check and revise a result.
VIGA~\citep{yin2026viga} builds a scene as a program in a loop of code, rendering, and comparison with the reference image. Concurrent work extends such core loops with geometric refinement, numerical optimization, and collision and support checks between objects~\citep{sun2026harmony,mazur2026agentstar,huang2026litereality}.
These systems are concerned with objects and rooms, however, none of their checks express what human contact requires.

Generative models, in turn, provide the parts of such a scene: they produce a textured mesh of an object or a clothed person from a single image~\citep{xue2024human3diffusion,xue2025gen3diffusion,xue2025infinihuman}, and a person registered to a body model stays re-posable~\citep{xue2023nsf,kostyrko2026avaimg}.
They produce each part on its own, and how the parts must meet is left open.

\methodname brings the person into this loop, with the interaction scene graph as the interface between geometric reconstruction and agentic refinement.
These same relations give geometric optimization its targets, give the agent its task and a measurable notion of human contact, and give a reviewer, which works in a separate call without the editor's context, criteria that are fixed before any edit and judged from views beyond the photograph.
\methodname thereby combines the building blocks of human--scene interaction methods with the knowledge and flexibility of agents, so that a contact that is not met can be repaired on either side, by moving the person or by revising the scene.

\section{Method}
\label{sec:method}
Given a single photograph $I$, \methodname reconstructs an editable scene $\mathcal{S}$ containing room geometry, separate object meshes, and textured people registered to SMPL-X~\cite{pavlakos2019expressive}. The reconstruction is organized around an interaction scene graph inferred from the photograph. Its person--object relations provide a shared specification: they identify geometric targets for contact optimization, unresolved interactions for agentic editing, and criteria for candidate assessment.

\methodname first constructs an initial scene using a fixed reconstruction pipeline. A contact solver then proposes bounded body updates, after which an editing agent addresses unresolved checks by revising people and scene assets. Geometric measurements and a separate multi-view review assess candidate scenes against fixed criteria (\cref{fig:overview}).

\subsection{What a Photograph Leaves Undetermined}
\label{sec:problem}
\begin{figure}[t]
\centering
\includegraphics[width=\linewidth]{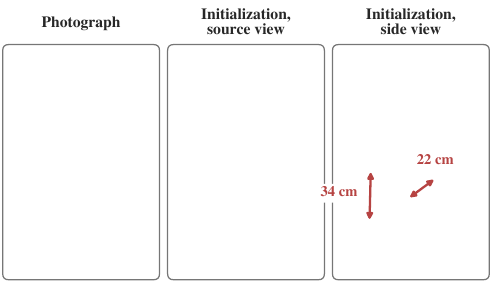}
\caption{\textbf{A photograph does not determine contact.} Our initial scene, before any refinement, reproduces the photograph (left) from the source camera (middle), yet from the side it leaves a gap of 34\,cm between the person and the sofa and of 22\,cm between the book and the hand that holds it (right). The side view shows only the person and the objects she touches.}
\label{fig:ambiguity}
\end{figure}

A single photograph constrains a scene through its projection, leaving ambiguity in the relative depth and shape of interacting surfaces. This ambiguity is particularly consequential at contact regions, where the participating surfaces often occlude one another. A reconstruction can therefore agree with the source image while failing to reproduce the depicted interaction in 3D.
\Cref{fig:ambiguity} illustrates this ambiguity in an initial reconstruction. The scene resembles the photograph from the source camera, yet a side view reveals a 34 cm gap between the person and the sofa and a 22 cm gap between the hand and the held book. These discrepancies expose relationships that source-view agreement alone does not adequately constrain. Monocular depth provides an initial layout, but errors in relative depth, scale, and shape can prevent the reconstructed surfaces from meeting.

Addressing these failures requires an explicit specification of the intended interactions, criteria for assessing them on the reconstructed scene, and the ability to revise both people and objects. \methodname connects these components through an interaction scene graph (\cref{sec:specification}). %

\subsection{The Interaction Scene Graph}
\label{sec:specification}
To turn inferred interactions into actionable reconstruction constraints, we represent them explicitly in an interaction scene graph. The graph identifies the participating entities and body regions, allowing the same relation to guide geometric optimization and subsequent assessment. \methodname parses each photograph into an interaction scene graph $\mathcal{G} = (\mathcal{V}, \mathcal{E})$ in a single forward call. Nodes $\mathcal{V}$ represent people, objects, and the room, while edges $\mathcal{E}$ represent object-support relations and person--object contact relations. Each person--object contact is represented as
\begin{equation}
\label{eq:relation}
r=(p,\,B_r,\,o,\,m_r,\,b_r),
\end{equation}
where \(p\) identifies the person, \(o\) identifies the target entity, and \(B_r\) selects body regions from a fixed partition of the SMPL-X surface into 32 regions. The interaction mode \(m_r\in\{\mathrm{rest},\mathrm{touch},\mathrm{grasp}\}\) records the intended interaction, while the observability tag \(b_r\in\{\mathrm{visible},\mathrm{hidden}\}\) records whether the contact is observable in the photograph or inferred from its context.

Grounding these relations in the reconstructed scene makes them actionable. The standardized body topology gives each selected region consistent vertex identities across candidate scenes, while the target entity identifies the geometry against which contact is assessed. Thus, a relation specifies which body regions should meet which entity, rather than applying a generic attraction between a person and nearby scene surfaces.
The same specification serves three roles. It supplies contact targets for the geometric solver, identifies interactions requiring agentic repair, and defines the relations assessed after revision. The interaction labels record their semantic meaning; the geometric test below provides a common proximity and penetration criterion.

\begin{figure}[t]
\centering
\includegraphics[width=\linewidth]{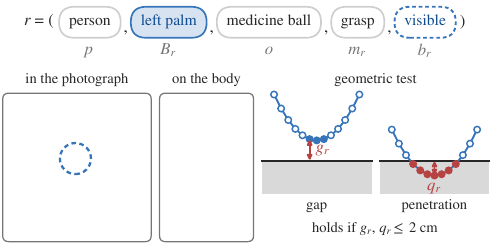}
\caption{\textbf{A contact relation.} Top: the relation by which the left palm grasps the medicine ball. Bottom: its place in the photograph, its body region $B_r$ on the registered body, and the two quantities measured on a candidate scene, the gap $g_r$ over the closest vertices of the region (blue) and the penetration $q_r$ over the vertices behind the target surface (red).}
\label{fig:specification}
\end{figure}

\subsection{Initial Scene Construction}
\label{sec:initial_scene}
Before refinement, a non-agentic fixed sequence of stages builds the initial scene $\mathcal{S}_0$ (\cref{fig:overview}b).
An image editor~\citep{openai2026chatgptimages2} removes people from the photograph to separate human reconstruction from object generation, and the edited image is aligned back to the source photograph.
From this image, we estimate depth and the floor~\citep{wang2025moge2accuratemonoculargeometry}, segment every object (SAM~3~\citep{carion2026sam3}), generate its mesh from an isolated reference image (Tripo~\citep{tripo2026h31}), and fit its pose and scale to the estimated depth.
The room is represented by planes fitted to the depth, with materials and lighting estimated from the photograph.

For each person, NLF~\citep{sarandi2024nlf} and WiLoR~\citep{potamias2025wilor} estimate the body and hands in a camera shared with the scene. People provide the metric-scale reference used to rescale the room. We additionally reconstruct a textured human mesh~\citep{tripo2026h31} from generated turnaround views~\cite{openai2026chatgptimages2} and register it to SMPL-X+D~\citep{kostyrko2026avaimg}. This representation retains the generated surface appearance while allowing articulated pose changes. The resulting scene provides an editable starting hypothesis.

\subsection{Relations in the 3D Scene}
\label{sec:acceptance}
Each person--object relation is assessed through complementary geometric measurements and multi-view inspection. Geometric measurements test whether the specified surfaces meet without excessive local penetration. Visual inspection assesses configuration errors that proximity alone cannot resolve, such as a hand approaching an inappropriate part of the target object.

\paragraph{Geometric Test.}
For a body region \(\beta\in B_r\), let \(P_\beta\) contain its posed surface vertices, and let \(d(v)\) denote the distance from vertex \(v\) to the target surface \(o\). Let \(P_\beta^\alpha\subseteq P_\beta\) contain the fraction \(\alpha\) of vertices closest to that surface. We define the relation gap \(g_r\) and local penetration \(q_r\) as:
\begin{equation}
\label{eq:contact-gap}
\begin{aligned}
g_r &= \max_{\beta\in B_r}\,\operatorname{median}_{\mathbf{v}\in P_\beta^{\alpha}} d(\mathbf{v}), \\
q_r &= \max_{\beta\in B_r}\,\max_{\mathbf{v}\in P_\beta^{-}} d(\mathbf{v}),
\end{aligned}
\end{equation}
where \(P_\beta^-\) contains vertices behind the local target-surface normal within 5 cm. A relation passes the geometric test when \(g_r\leq\tau\) and \(q_r\leq\tau\), using \(\alpha=0.15\) and \(\tau=2\) cm throughout.
Evaluating the closest fraction permits partial contact, such as a thigh resting on a cushion edge. Taking the maximum over body regions requires every specified region to satisfy the gap criterion. These measurements assess proximity and local penetration as in \cref{fig:specification} right bottom.

\paragraph{Visual Review and Acceptance.} 
Candidate scenes are rendered from multiple viewpoints, including the source view, opposing overviews, hand and foot close-ups, and cutaways. An agent assesses this evidence and returns a verdict \(v_r\in\{\mathrm{pass},\mathrm{fail},\mathrm{uncertain}\}\). A relation is accepted when it passes the geometric test with no visual failure:
\begin{equation}
\label{eq:acceptance}
a_r(\mathcal{S})=\big[\,g_r\le\tau\,\big]\wedge\big[\,q_r\le\tau\,\big]\wedge\big[\,v_r\neq\text{fail}\,\big].
\end{equation}
An uncertain visual verdict therefore does not independently reject a relation that satisfies the numerical criteria.
Contact checks are combined with layout, asset, pose, body-integrity, and appearance checks in a quality contract \(\mathcal C\). We denote unresolved checks by \(\mathcal O(S)\subseteq\mathcal C\). %

\begin{figure*}[t]
\centering
\includegraphics[width=\textwidth]{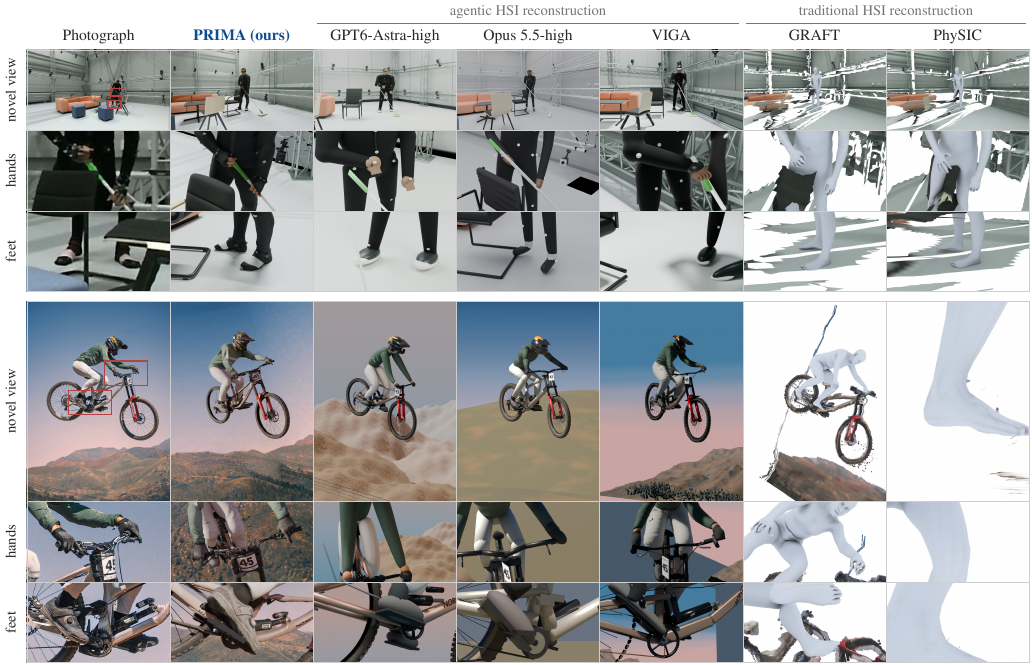}
\caption{\textbf{Qualitative comparison away from the source view.} A PROX frame (top) and an in-the-wild photograph (bottom), each shown from a camera moved 35$^\circ$ around the scene, with close-ups of the hands and the feet (red boxes). \methodname reconstructs a textured person whose hands hold the mop and the handlebar and whose feet rest on the floor and the pedals, whereas the agents place simplified bodies near their objects and the geometry-based methods return a surface that tears apart.}
\label{fig:comparison}
\end{figure*}

\subsection{Interaction-Guided Scene Revision}
\label{sec:refinement-method}
A failed interaction can arise from errors in body placement, object geometry, or their combination. PRIMA supports revision on both sides through bounded body optimization and agentic scene editing.

\paragraph{Bounded Body Optimization.}
The contact solver binds the selected body regions to nearest facing target patches $\Pi_r$. For the relations \(\mathcal R_p\) involving person $p$, it optimizes pose updates $\Delta\boldsymbol{\theta}$ and translation $\mathbf{t}$:
 \begin{equation}
\label{eq:solver}
\min_{\Delta\boldsymbol{\theta},\,\mathbf{t}}\;\frac{1}{|\mathcal{R}_p|}\sum_{r\in R_p} w_r\,E_{\text{con}}(r)+E_{\text{pen}}+E_{\text{2D}}+E_{\text{reg}},
\end{equation}
Here, \(E_{\mathrm{con}}\) measures robust distances between bound body vertices and target patches, \(E_{\mathrm{pen}}\) penalizes deep penetration, \(E_{\mathrm{2D}}\) preserves joint reprojection, and \(E_{\mathrm{reg}}\) regularizes updates. Bounds limit joint rotations to \(30^\circ\), translation magnitude to 30 cm, and keypoint-error growth to five pixels, together with a bound on deep-penetration growth. The solver runs first to provide a bounded geometric correction before agentic refinement.

\paragraph{Agentic Scene Editing.}
Some interactions cannot be resolved through body motion alone. An overly deep generated seat, for example, may prevent contact without compromising the body's pose or image alignment. The editing agent addresses unresolved checks using tools to inspect renders, measure relations, invoke the contact solver, re-pose people, and revise object assets, placement, scale, materials, and lighting. Starting from the solver-refined scene \(S_k\), refinement proceeds as:
\begin{equation}
\label{eq:loop}
\mathcal{S}_{k+1}=\operatorname{Edit}\big(\mathcal{S}_k,\;\mathcal{O}(\mathcal{S}_k)\big),
\end{equation}
Each candidate is assessed using the geometric tests and multi-view review described in Sec. 3.4. For unresolved checks, the reviewer cites supporting images and names a next action. Findings are returned to the editor grouped by type, guiding subsequent revisions. The loop terminates when all checks are satisfied, \(\mathcal O(S_k)=\varnothing\), or when the time budget is exhausted.

\paragraph{Fixed Assessment Protocol.} The editor can read the quality contract but cannot alter its criteria. Evidence used for candidate review is rendered by the system from prescribed viewpoints. Review occurs in a separate model context containing the contract and system-rendered evidence, without the editor's reasoning or previous verdicts. The registered human surface is preserved during refinement, while articulated pose, position, and overall scale may change. A dedicated integrity check compares delivered body geometry with the initial scan, allowing declared repairs of structural defects such as spikes or holes. These controls keep assessment tied to the original specification while permitting body motion and scene revision.

\section{Experiments}
\label{sec:exp}

\subsection{Experimental Setup}
\label{sec:setup}

\paragraph{Datasets.}
We evaluate across 34 scenes spanning three sources: 10 frames from the quantitative subset of PROX~\citep{hassan2019resolving} (providing ground-truth SMPL-X bodies and static scene scans), 11 frames from HOI-M3~\citep{zhang2024hoim3} (featuring 24 people interacting with furniture and handheld objects, with ground-truth SMPL-X and object meshes), and 13 challenging in-the-wild photographs without ground truth.

\paragraph{Baselines.}
We benchmark against two distinct families of human-scene reconstruction methods: \emph{1) Geometry-Based HSI Methods}: Represented by PhySIC~\cite{ym2025physic} and GRAFT~\cite{ym2026graft}, which recover people and scenes as depth maps via optimization or feed-forward prediction, and by HolisticMesh~\cite{weng2021holistic} (in Supp.Mat.); \emph{2) Agentic Reconstruction Methods}: General coding agents (GPT6-Astra-high and Opus 5.5-high) tasked with rebuilding the photographed scene as a single Blender file, alongside VIGA powered by GPT6-Astra-high.

\begin{table*}[t]
\centering
\resizebox{\textwidth}{!}{%
\begin{tabular}{clcccccccccccc}
\toprule
 &  &  & \multicolumn{3}{c}{\textbf{Interaction}} & \multicolumn{2}{c}{\textbf{Geometry}} & \multicolumn{2}{c}{\textbf{Source view}} & \multicolumn{2}{c}{\textbf{Human (1--5)}} & \multicolumn{2}{c}{\textbf{VLM (1--5)}} \\
\cmidrule(lr){4-6} \cmidrule(lr){7-8} \cmidrule(lr){9-10} \cmidrule(lr){11-12} \cmidrule(lr){13-14}
\textbf{Data} & \textbf{Method} & \textbf{Holistic} & F1\,$\uparrow$ & F1$_\text{h}$\,$\uparrow$ & Pen.\,(cm)\,$\downarrow$ & PA-MPJPE\,(mm)\,$\downarrow$ & CD-o\,(cm)\,$\downarrow$ & IoU$_\text{p}$\,$\uparrow$ & IoU$_\text{o}$\,$\uparrow$ & Overall\,$\uparrow$ & Inter.\,$\uparrow$ & Overall\,$\uparrow$ & Inter.\,$\uparrow$ \\
\midrule
\multirow{6}{*}{\rotatebox{90}{PROX}} & PhySIC~\citep{ym2025physic} & \xmark & 0.28 & 0.32 & -- & \textbf{36.4} & -- & \textbf{0.79} & -- & \textbf{1.19} & 1.79 & \textbf{1.98} & \textbf{2.25} \\
 & GRAFT~\citep{ym2026graft} & \xmark & \textbf{0.36} & \textbf{0.45} & -- & 36.9 & -- & 0.77 & -- & 1.17 & \textbf{1.95} & 1.95 & \textbf{2.25} \\
\cmidrule(l){2-14}
 & GPT6-Astra-high & \cmark & 0.20 & 0.13 & 9.0 & 79.6 & -- & 0.37 & -- & 2.56 & 2.78 & 3.15 & 2.80 \\
 & Opus~5.5-high & \cmark & 0.27 & 0.31 & 4.4 & 63.8 & -- & 0.63 & -- & 3.27 & 2.76 & 3.00 & 2.58 \\
 & VIGA~\citep{yin2026viga} & \cmark & 0.13 & 0.30 & 7.4 & 68.6 & -- & 0.53 & -- & 3.27 & 3.49 & 3.60 & 2.98 \\
 & \methodname (ours) & \cmark & \textbf{0.44} & \textbf{0.52} & \textbf{1.3} & \textbf{47.1} & -- & \textbf{0.79} & -- & \textbf{4.86} & \textbf{4.76} & \textbf{4.27} & \textbf{4.38} \\
\midrule
\multirow{6}{*}{\rotatebox{90}{HOI-M3}} & PhySIC~\citep{ym2025physic} & \xmark & 0.09 & 0.07 & -- & 27.0 & 43.2$^\dagger$ & \textbf{0.78} & -- & \textbf{1.21} & 1.36 & 1.98 & 2.03 \\
 & GRAFT~\citep{ym2026graft} & \xmark & \textbf{0.13} & \textbf{0.08} & -- & \textbf{26.8} & \textbf{26.6}$^\dagger$ & 0.77 & -- & \textbf{1.21} & \textbf{1.99} & \textbf{2.00} & \textbf{2.09} \\
\cmidrule(l){2-14}
 & GPT6-Astra-high & \cmark & 0.37 & 0.41 & 2.6 & 51.7 & 22.1 & 0.64 & 0.55 & 2.87 & 3.13 & 2.89 & 3.02 \\
 & Opus~5.5-high & \cmark & 0.44 & 0.48 & 2.3 & 60.2 & 14.5 & 0.76 & 0.74 & 2.70 & 3.06 & 2.55 & 2.71 \\
 & VIGA~\citep{yin2026viga} & \cmark & 0.43 & 0.62 & 3.3 & 58.1 & 24.6 & 0.60 & 0.45 & 3.05 & 3.28 & 3.02 & 2.95 \\
 & \methodname (ours) & \cmark & \textbf{0.66} & \textbf{0.72} & \textbf{0.8} & \textbf{34.6} & \textbf{9.8} & \textbf{0.83} & \textbf{0.78} & \textbf{4.87} & \textbf{4.74} & \textbf{4.12} & \textbf{4.21} \\
\bottomrule
\end{tabular}
}
\caption{\textbf{Comparison on PROX and HOI-M3.} \methodname recovers contact most accurately on both datasets, with the least penetration, the most accurate objects, and the highest ratings, while its body pose is second to that of the geometry-based methods. Bold marks the best result among the geometry-based (\xmark) and among the agentic (\cmark) methods. $^\dagger$Point cloud segmented with ground-truth masks.}
\label{tab:comparison}
\end{table*}

\paragraph{Metrics.}

Performance is evaluated across four axes (\cref{tab:comparison}): \emph{1) Interaction} (body and hand contact F1 scores within a 3 cm threshold, and maximum penetration depth); \emph{2) Geometry} (PA-MPJPE for body joints and Chamfer distance CD-o for interacting objects on HOI-M3; \emph{3) Source View Agreement} (silhouette IoU for people $\text{IoU}_\text{p}$ and objects $\text{IoU}_\text{o}$); and \emph{4) Perceptual Quality} (30 human evaluators and VLM judge Gemini~3.1~Pro ratings from 1 to 5 for overall fidelity and physical interaction plausibility).

\subsection{Comparison with Prior Methods}
\label{sec:comparison}

\begin{figure*}[t]
\centering
\includegraphics[width=\linewidth]{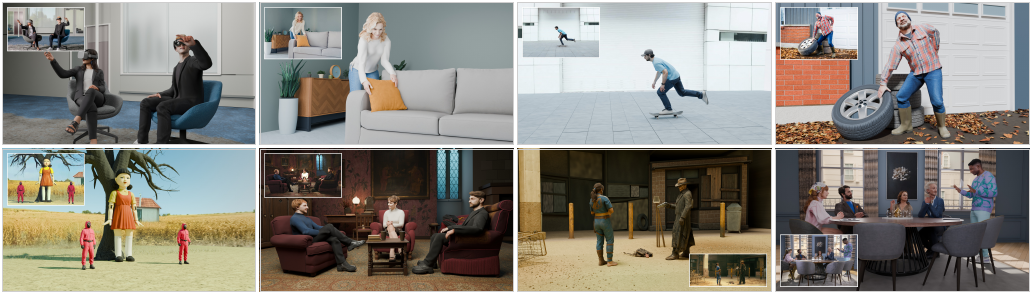}
\caption{\textbf{Reconstructions of further photographs.} Each reconstruction by \methodname is seen from a new viewpoint, with the input photograph in a corner. Top: everyday photographs. Bottom: stills from Squid Game (2021), Harry Potter 20th Anniversary: Return to Hogwarts (2022), Fallout (2024), and Emily in Paris (2020), which belong to their owners and are shown as inputs for research.}
\label{fig:gallery}
\end{figure*}
\begin{figure*}[t]
\centering
\includegraphics[width=\linewidth]{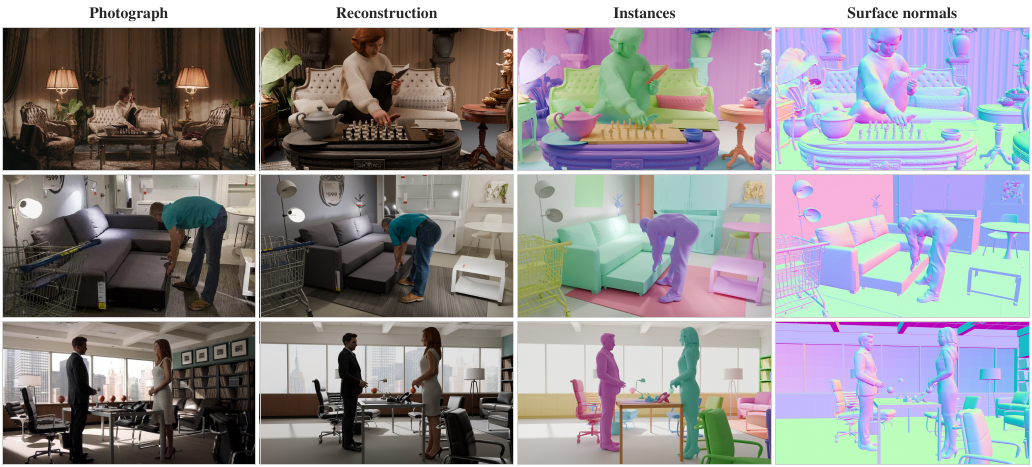}
\caption{\textbf{A reconstruction is a set of separate meshes.} For three photographs, the reconstruction by \methodname seen from a new viewpoint, and the same view with one colour per instance and as surface normals. Every person and every object is a mesh of its own. First and last row: stills from The Queen's Gambit (2020) and Suits (2011), which belong to their owners and are shown as inputs for research.}
\label{fig:decomposition}
\end{figure*}

\paragraph{Bridging the Geometry-Agent Divide.}
As reported in~\Cref{tab:comparison}, prior methods partition into two complementary yet flawed families. \emph{Geometry-based HSI methods} (PhySIC, GRAFT) recover initial poses well from estimated depth, but suffer from structural blindness: because estimated depth captures only visible surfaces rather than occluded contact geometry, they fail entirely on complex interactions and handheld objects (achieving a contact F1 $\le 0.13$ on HOI-M3). Conversely, \emph{general agentic baselines} (Astra/Opus agents, VIGA) build complete, separate objects, but lack human-centric constraints, leaving contacts unaddressed or bodies floating. PRIMA successfully bridges this divide by injecting explicit human-object interaction guidance into the agentic refinement loop via the interaction scene graph.  

\paragraph{Quantitative Superiority in Interaction.}
PRIMA drastically outperforms all baselines on contact fidelity. On PROX, PRIMA achieves a contact F1 of $0.44$, representing a $22\%$ improvement over the best geometry-based method ($0.36$) and a $63\%$ improvement over the best agent ($0.27$). On HOI-M3, PRIMA reaches an F1 of $0.66$ (vs. $0.44$ for the best agent and $\le 0.13$ for geometry methods). Crucially, PRIMA excels on the hands (the smallest and most frequently occluded and contact-heavy regions) achieving hand contact F1 scores of $0.52$ (PROX) and $0.72$ (HOI-M3), while reducing scene penetration to at most $1.3$ cm.   

\paragraph{Reconstruction Accuracy.} In body pose, \methodname stays within 8--11\,mm of the geometry-based methods PhySIC and GRAFT and is well ahead of the general agents, whose PA-MPJPE exceeds 50\,mm on both datasets. \methodname thus retains the pose accuracy of geometry-based reconstruction while establishing the contacts that these methods leave open. It also achieves the lowest object Chamfer distance, 9.8\,cm on HOI-M3 compared with 14.5\,cm for the best baseline, and its silhouettes agree with the photograph as well as those of any baseline.

\paragraph{Perceptual Quality and Qualitative Comparison.} Evaluated by our VLM judge, PRIMA receives top marks for both overall scene quality and physical interaction plausibility, leading the best baseline by at least 0.67 and 1.16 points, respectively. Across all 34 evaluation images, PRIMA alone achieves the highest rating on 30 images for overall quality and on 29 images for interaction. These perceptual scores align directly with our visual findings: as illustrated in~\Cref{fig:comparison} from novel viewpoints, geometry-based methods yield untextured surfaces that tear apart during camera motion, while general agents treat people as simplified mannequins and fail at fine-grained contact. In contrast, PRIMA reconstructs a textured, registered person whose hands hold the handheld objects and whose feet rest on furniture and pedals, in line with the quantitative ratings. \Cref{fig:gallery} shows reconstructions of eight further photographs from new viewpoints, four of them stills from films and series. \Cref{fig:decomposition} shows three reconstructions with one colour per instance and as surface normals: each person and each object is a separate mesh. Please refer to Supp.Mat. for more qualitative comparisons and results.

\subsection{Refinement Analysis}
\label{sec:ablation}
\begin{table}[t]
\centering
\resizebox{\columnwidth}{!}{%
\begin{tabular}{lcccccc}
\toprule
\textbf{Variant} & \textbf{Graph} & \textbf{Agent} & F1\,$\uparrow$ & F1$_\text{h}$\,$\uparrow$ & Pen.\,(cm)\,$\downarrow$ & CD-o\,(cm)\,$\downarrow$ \\
\midrule
Initialization & \xmark & \xmark & 0.33 & 0.36 & 1.9 & 18.8 \\
Unguided Agent & \xmark & \cmark & 0.35 & 0.38 & 1.6 & 14.9 \\
Contact Solver & \cmark & \xmark & 0.48 & 0.53 & 1.8 & 12.2 \\
\methodname (ours) & \cmark & \cmark & \textbf{0.66} & \textbf{0.72} & \textbf{0.8} & \textbf{9.8} \\
\bottomrule
\end{tabular}
}
\caption{\textbf{Comparison of refinement configurations on HOI-M3.} All configurations share the same initialization. Relation-driven contact optimization improves contact reconstruction, while PRIMA's combined optimization, editing, and review achieves the highest contact F1, lowest penetration and Chamfer distance.}
\label{tab:ablation}
\end{table}

\Cref{tab:ablation} compares four refinement configurations, all starting from the same reconstructed scene: \textbf{Initialization}, without further refinement; \textbf{Unguided agent}, which edits the initial scene without the interaction specification, quality contract, contact solver, or reviewer; \textbf{Contact solver}, which optimizes the body using the inferred relation targets without agentic editing; and \textbf{PRIMA}, which combines relation-driven contact optimization with agentic editing and review. The two agent configurations use the same underlying model and resource limits. The comparison assesses the four configurations as complete systems.

\begin{figure*}[t]
\centering
\includegraphics[width=\linewidth]{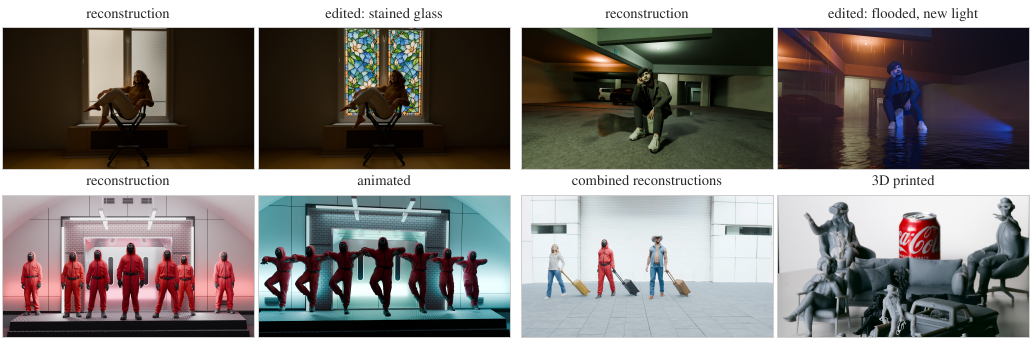}
\caption{\textbf{Using a reconstruction.} Top: two scenes as reconstructed and after an edit, a window replaced by stained glass and a garage flooded under new light. Bottom: a scene as reconstructed and with its people driven by a dance (a still from Squid Game, 2021); people of three reconstructions in the scene of a fourth; and reconstructed scenes as 3D prints, beside a drinks can for scale.}
\label{fig:editing}
\end{figure*}

\paragraph{Contact Reconstruction.}
On HOI-M3, unguided agent refinement changes contact F1 from 0.33 to 0.35, while relation-driven contact optimization raises it to 0.48. The full PRIMA configuration reaches 0.66. Hand contact follows the same pattern: F1 increases from 0.36 at initialization to 0.38 with the unguided agent, 0.53 with the contact solver, and 0.72 with PRIMA. These results show that explicit contact optimization improves the initial reconstruction, while the complete interaction-guided editing and review process provides further gains.

\paragraph{Complementary Geometric Improvements.}
The configurations also differ in how they improve the scene. Contact optimization raises contact F1 while leaving penetration nearly unchanged, from 1.9 to 1.8 cm. PRIMA further reduces penetration to 0.8 cm and object Chamfer distance from 12.2 to 9.8 cm. The unguided agent also improves object geometry, reducing Chamfer distance from 18.8 to 14.9 cm, despite its limited contact improvement. Together, these results support combining geometric contact optimization with interaction-guided scene revision. Consistent with this role, object silhouette IoU increases from 0.64 after contact optimization to 0.78 after PRIMA's agentic refinement.

\paragraph{Specification Accuracy and Acceptance.}
Against ground truth, 91/110 testable graph relations (83\%) satisfy the 3 cm contact threshold on PROX and HOI-M3, while the graph identifies 17/29 ground-truth person--object contact pairs (59\%) on HOI-M3. Across 34 scenes, geometric passage increases from 45/185 relations (24\%) at initialization to 103/185 (56\%) after contact optimization and 176/185 (95\%) at delivery. Among 160 geometrically testable relations assessed in the final review, 143 (89\%) also receive no visual failure. Geometric and visual checks are complementary: across 208 reviews including intermediate candidates, visual review rejects 74/936 relation assessments passing geometric test.

\subsection{Using the Reconstructed Scene}
\label{sec:editing}
A delivered scene consists of a room, a separate mesh for every object, and a textured body registered to SMPL-X for every person, so it can be used like an authored 3D scene. \Cref{fig:editing} shows four such uses. Lights, materials, and surroundings can be exchanged, and elements of different reconstructions can be combined in one scene. Relighting~\citep{xue2026georelight,ma2026livelight}, object editing~\citep{he2026geoedit}, and motion transfer~\citep{ma2026fastvmt} are otherwise carried out by models that work on images and video; here they are operations on an explicit scene. Since the body surface stays registered to the body model throughout refinement, a reconstructed person can be driven by a motion sequence inside the reconstructed scene. Finally, the scene can be exported and 3D printed.

\section{Conclusion}
\label{sec:conclusion}
\label{sec:limitations}
We presented \methodname, which reconstructs an editable 3D scene with textured, re-posable people from a single photograph. Its interaction scene graph provides a shared specification for geometric optimization, agentic scene revision, and candidate assessment. \methodname improves contact reconstruction over the evaluated baselines and achieves the lowest penetration in our comparison (\cref{tab:comparison}). Reconstructions of in-the-wild photographs further demonstrate its applicability to diverse interactions.

A natural next step is to incorporate physical simulation into reconstruction. Our geometric checks assess proximity and local penetration; simulators such as MuJoCo~\cite{todorov2012mujoco} could add support, balance, and contact forces to them, providing physical feedback to guide scene revision.

\section*{Acknowledgements}
We thank Carter Multz for 3D printing our reconstructions.
The project is funded by Impossible Inc.
The authors thank the International Max Planck Research School for Intelligent Systems (IMPRS-IS) for supporting PYM.
GPM was supported by the German Federal Ministry of Education and Research (BMBF): T\"ubingen AI Center, FKZ: 01IS18039A, and by the Deutsche Forschungsgemeinschaft (DFG, German Research Foundation) -- 409792180 (Emmy Noether Programme, project: Real Virtual Humans).
GPM is a member of the Machine Learning Cluster of Excellence, EXC number 2064/1 -- Project number 390727645, and is supported by the Carl Zeiss Foundation. 
YX and PYM are allowed to change their orders
on their resume and website.

{\small
\bibliographystyle{ieeenat_fullname}
\bibliography{main}
}

\clearpage
\appendix
\setcounter{equation}{0}
\setcounter{table}{0}
\setcounter{figure}{0}
\renewcommand{\theequation}{S\arabic{equation}}
\renewcommand{\thetable}{S\arabic{table}}
\renewcommand{\thefigure}{S\arabic{figure}}
\renewcommand{\theHequation}{supp.\arabic{equation}}
\renewcommand{\theHtable}{supp.\arabic{table}}
\renewcommand{\theHfigure}{supp.\arabic{figure}}
\maketitlesupplementary

\begin{strip}
\centering
\vspace{-2.2em}
\includegraphics[width=\linewidth]{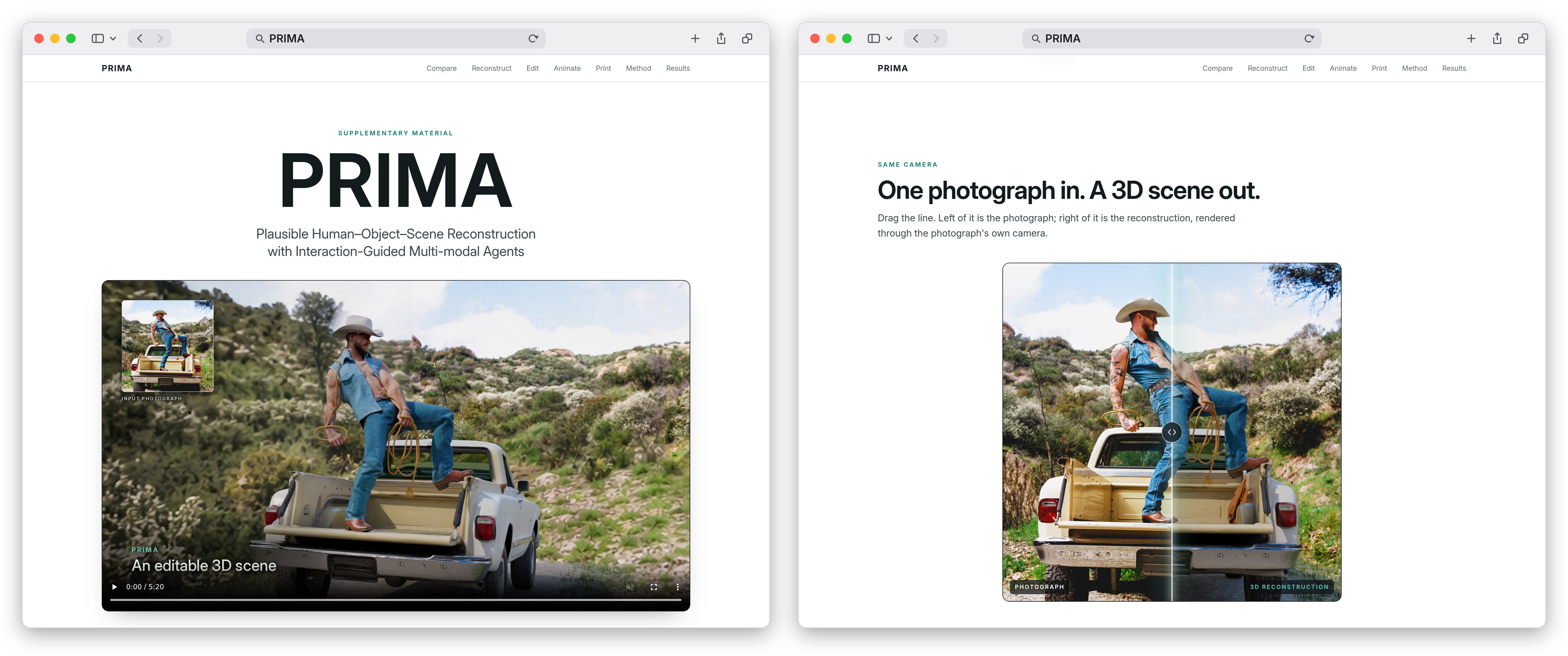}
\captionof{figure}{\textbf{The supplementary web page.} The page opens with the supplementary video (left). Below it, the reader can drag a line across a photograph to compare it with the reconstruction rendered from the same camera (right). Further sections hold clips of reconstructions seen from moving cameras, of edits, and of animations, and photographs of 3D prints.}
\label{fig:supp-webpage}
\end{strip}

\noindent
This supplementary material consists of this document, a video, and a web page.
The video shows reconstructions from moving cameras, with close-ups of hands and feet, followed by edits and animations of the reconstructed scenes and by photographs of 3D prints.
The web page (\cref{fig:supp-webpage}) presents the same results as short clips and lets the reader compare photographs with their reconstructions rendered from the source camera.
This document gives the implementation details of \methodname (\cref{app:implementation}) and of the evaluation (\cref{app:evaluation}), reports additional quantitative results (\cref{app:results}), and shows the results of the six rated methods on all 34 evaluation images (\cref{app:qualitative}).

\section{Implementation Details}
\label{app:implementation}
\begin{figure*}[t]
\centering
\includegraphics[width=\linewidth]{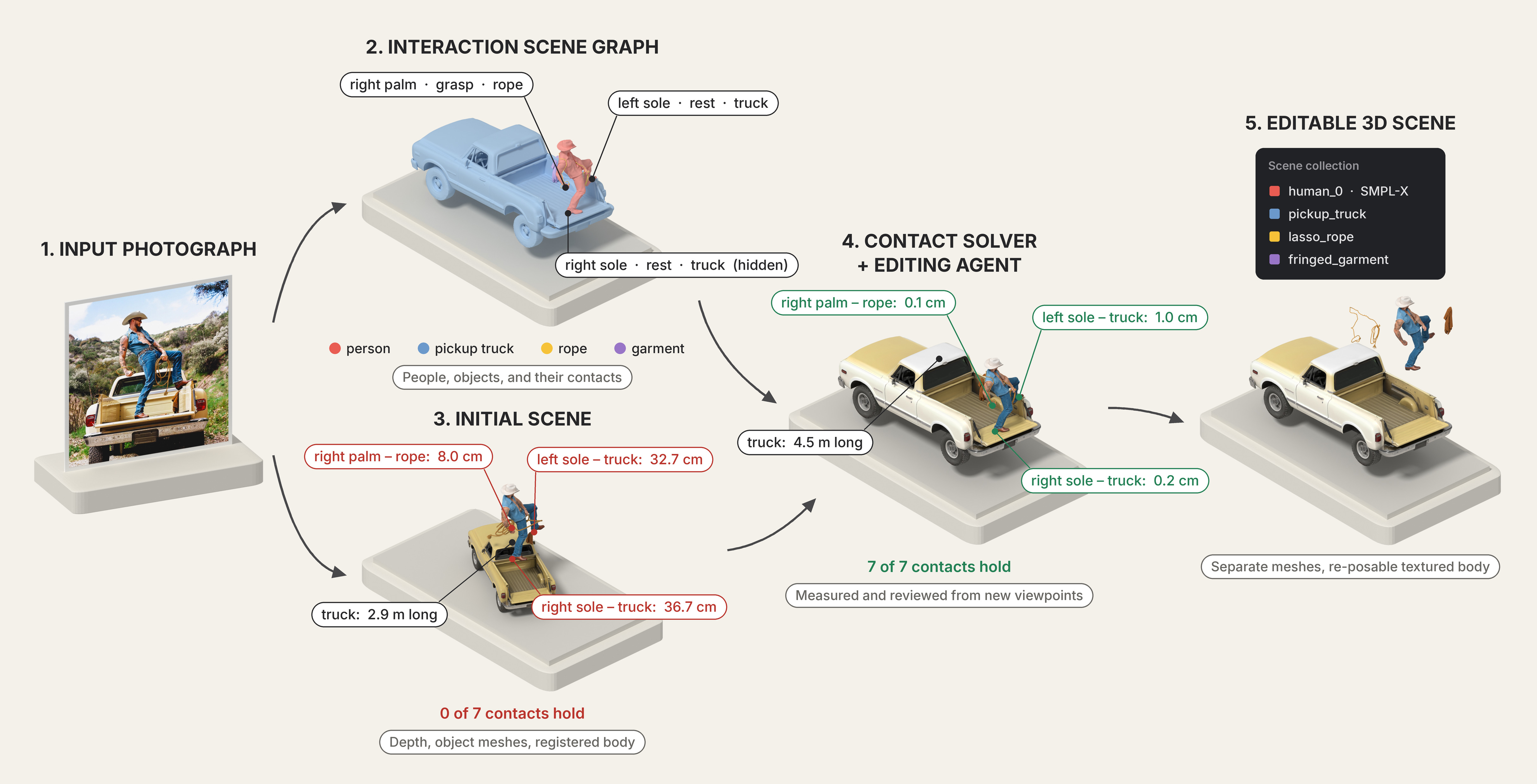}
\caption{\textbf{One photograph followed through \methodname.} (1)~The input photograph. (2)~The interaction scene graph (\mainref{sec:specification}) names the entities and their contact relations; three of the seven relations of the person are labelled, one of them hidden in the photograph. (3)~In the initial scene (\mainref{sec:initial_scene}), none of the seven relations passes its test: over the seven, the gaps reach 37.0\,cm, and the truck is 2.9\,m long. (4)~After the contact solver and the editing agent (\mainref{sec:refinement-method}), all seven pass, with gaps of at most 1.6\,cm, and the truck is 4.5\,m long. (5)~The delivered scene consists of separate meshes and a textured body registered to \smplx, here moved apart. The four scenes are shown from one camera at one scale, without their background; the numbers are measured in the initial and in the delivered scene of this run.}
\label{fig:supp-overview}
\end{figure*}

This section completes \mainref{sec:method} of the main paper.
All language-model calls of \methodname, namely the inference of the interaction scene graph, the editing agent, and the reviewer, use GPT6-Astra-high.
\Cref{fig:supp-overview} follows one photograph through the stages of the method, with three of its contact relations as they are measured in the initial and in the delivered scene.

\paragraph{Interaction scene graph.}
The graph (\mainref{sec:specification}) is inferred from the photograph in a single call with a fixed output schema, which lists the people, the objects, the room, the support relations between objects, and the contact relations of \mainref{eq:relation}.
The body regions $B_r$ are chosen from a partition of the \smplx surface into 32 regions: head, neck, chest, belly, back, and hips, and, for each side of the body, shoulder, bicep, tricep, inner and outer forearm, palm, back of the hand, front and back of the thigh, shin, calf, sole, and top of the foot.
A relation may also name the part of the target that is touched, such as the seat of a chair.
The same call assigns the observability tag: a contact is \emph{visible} if the photograph shows the touching surfaces, as for fingers around a book, and \emph{hidden} if the body or the clothing conceals them, as under a seated thigh.

\paragraph{Initial scene.}
\label{app:initialization}
The initial scene (\mainref{sec:initial_scene}) is built by a fixed sequence of stages.
Each stage ends with a numerical check; a generation stage that fails its check is repeated once, and a second image editor serves as a fallback for the first.
\emph{(i) Empty scene.}
The image editor removes the people from the photograph.
The result is registered to the photograph and accepted if the median residual on the background is at most 2\,px and no person is detected in it.
Depth is estimated for this image and aligned with the depth of the photograph on the unchanged background, where the median residual may be at most 6\,cm or 2\% of the distance.
\emph{(ii) Objects.}
Every object of the graph is segmented in the empty image, in which no person occludes it, and its mesh is generated from an isolated reference image.
Pose and scale of the mesh are fitted to the depth, and the fit is accepted if the visible surface lies within 15\,cm of the observed depth.
An object that is cut by the image border and fails this check is passed on to the editing agent as an open item.
\emph{(iii) People.}
The bodies and the room are brought to a common metric scale, for which the people are the reference.
After this step, the projection of a body may have moved by at most 8\,px, and at least 60\% of its vertices must project into the mask of the person.
\emph{(iv) Textured bodies.}
For each person, the image editor generates an image of the person in an A-pose and, from it, a sheet of four views from the front, the left, the back, and the right, whose heights must agree within 3\%.
The textured mesh generated from these views is registered to SMPL-X+D~\citep{kostyrko2026avaimg}; if no sheet passes, the mesh is generated from the front view alone.
\emph{(v) Room.}
The floor and up to four walls are fitted as planes to the depth of the empty image, and materials and lighting are estimated from the photograph.
Once the stages have run, the scene is sealed: refinement works on copies of it, and the sealed scene remains the reference for the body surfaces (see below).

\paragraph{Geometric test.}
In \mainref{eq:contact-gap}, the gap of a region is the median distance over the closest 15\% of its vertices, and over at least four of them.
The set $P_\beta^-$ contains the vertices that lie behind the local surface normal of the target and within 5\,cm of the surface; if it is empty, the penetration of the region is zero.
The values $\alpha=0.15$ and $\tau=2$\,cm are the same for every relation of every scene, so the test is not adapted to individual images.
Contacts between two people, and between two parts of the same body, have no geometric test and are judged from the renders alone.

\paragraph{Contact solver.}
The solver of \mainref{eq:solver} binds each region of a relation to the closest facing points of its target.
A relation whose target lies more than 50\,cm from the region is not bound and stays open for the editing agent.
The contact term $E_\text{con}$ is a Geman--McClure penalty with a scale of 5\,cm on the distance between the bound vertices and their target points, with $w_r=1$ for visible and $w_r=\tfrac12$ for hidden contacts.
$E_\text{pen}$ is the squared depth of body vertices that lie behind a surface of the scene, $E_\text{2D}$ is the confidence-weighted squared reprojection error of the body joints with respect to the 2D keypoints detected in the photograph, and $E_\text{reg}$ penalizes the magnitude of the pose update and of the translation.
All four terms have unit weight, with distances measured in units of 1\,cm and reprojection errors in units of 10\,px.
The pose update is restricted to the kinematic chain that can move a bound region: shoulder, elbow, and wrist for a hand or forearm, shoulder and elbow for an upper arm, hip, knee, and ankle for a foot or lower leg, and hip and knee for a thigh.
A contact of the torso moves only the translation, and the neck, the head, and the fingers are never moved.
We run 150 steps of Adam with a learning rate of 0.02, clamp each joint update to $30^\circ$ and the translation to 30\,cm after every step, and keep the best iterate.
The result is committed only if the keypoint error grows by at most 5\,px and the fraction of vertices that penetrate deeper than 1\,cm by at most 0.02, so that contact is not obtained at the expense of the photograph.

\paragraph{Editing agent.}
The editing agent (\mainref{sec:refinement-method}) is a coding agent that works in the folder of the scene with a fixed set of command-line tools.
With them it can render any view, measure any relation, invoke the contact solver, re-pose and move people, move, rescale, or rebuild objects with the image editor and the mesh generator of the initialization, and adjust materials and lighting.
For its measurements, the 32 body regions are extended by the two hands as a whole and by the tips of thumb, index, and middle finger.
The agent submits one candidate at a time for review.
Refinement is limited to four hours of wall-clock time and to fixed numbers of image-generation and mesh-generation requests.

\paragraph{Review.}
For every submitted candidate, the system renders the evidence and passes it, together with the contract, to the reviewer in a separate model call (\mainref{sec:acceptance}).
The evidence comprises
the photograph next to the render from the source camera;
crops of the hands and feet, each as photograph and render side by side;
two overviews with the room hidden, from azimuths of $35^\circ$ and $-45^\circ$ at an elevation of $25^\circ$;
for every person, the hands and the feet from three directions each;
a close-up of every object that the image border cuts;
a sheet of every body in a neutral pose;
and, for up to eight relations with a geometric test, cutaway views from $\pm60^\circ$ that show only the person and the target.
For every check, the reviewer returns one of the verdicts pass, fail, and uncertain, cites the images that support it, and names a next action.
A hidden contact cannot be confirmed in any view; uncertain is its expected verdict, and by \mainref{eq:acceptance} the geometric test then decides.

\paragraph{Quality contract.}
The contract $\mathcal{C}$ is compiled from the graph before refinement and does not change afterwards.
It holds one check for every contact relation; for every person, checks of the pose of the body, the head, both hands, and both feet, and of the body surface; for every object, a check of its layout, and of its completed shape if the image border cuts it; and, in scenes with several people, a check for every pair of them.
A check of the overall appearance is reported to the agent but does not count as unresolved.
The check of the body surface compares the delivered surface with the sealed one in a neutral pose, vertex by vertex.
It accepts a change only as a declared repair of one of four defects of the generated mesh, namely a spike, a hole or tear, a duplicated or detached accessory, and a self-intersection; any other change has to be undone by restoring the sealed surface.

\section{Evaluation Details}
\label{app:evaluation}
This section completes the description of the experimental setup in \mainref{sec:setup} of the main paper.

\paragraph{Evaluation Data.}
The 10 PROX frames are taken from different sequences of the quantitative subset, and the 11 HOI-M3 frames show 24 people in total.
Both sets were chosen by hand from a random sample of frames before any method was run on them.
All methods receive the same single photograph of each scene as their only input.

\paragraph{Baselines.}
PhySIC~\cite{ym2025physic}, GRAFT~\cite{ym2026graft}, and HolisticMesh~\cite{weng2021holistic} are run with their official implementations.
GRAFT is evaluated in the configuration of its public demo.
HolisticMesh requires detected objects as input and returns a result on 26 of the 34 images; none is detected on 2 images of HOI-M3 and on 6 in-the-wild photographs.
The two general coding agents, GPT6-Astra-high and Opus~5.5-high, are run once per image in a clean environment with Blender, with the photograph and the same instruction for every image: ``Reconstruct the complete 3D scene in scene.jpg, including the room, all the furniture and objects, and the people, and save it as a single Blender file output/scene.blend in which every person and every object is a separate mesh object.''
VIGA is run with its default settings for static scenes and GPT6-Astra-high, the model that \methodname also uses.
We do not include methods for human--object contact reconstruction~\citep{nam2024contho,cseke2025pico,dwivedi2025interactvlm}: they recover a person together with the objects being handled but not the surrounding scene, which all methods compared here reconstruct.

\paragraph{Contact.}
A body vertex is considered to be in contact if it lies within 3\,cm of the scene, and this rule is applied identically to the ground truth and to every method.
The F1 score is computed over the contact vertices of all people of a dataset, once for the whole body and once for the hands alone.
The scene against which a vertex is tested is the set of ground-truth objects on HOI-M3, the scene scan on PROX, and, for a prediction, the reconstruction of the respective method; on PROX and for predictions, the floor is first removed with a plane fitted to the same geometry.
A person that a method misses or cannot process is counted with all of its ground-truth contacts missed.
On PROX, the ground-truth body used for contact is posed with the male body model, which reproduces the meshes released with the dataset.

\paragraph{Objects and penetration.}
The Chamfer distance of the objects is computed on HOI-M3 for the objects with which a person interacts, after the alignment of that person.
Because PhySIC and GRAFT output a point cloud without object instances, we segment it with the ground-truth object masks for this measure.
Penetration is the largest depth at which a body vertex lies inside an object of the reconstructed scene.
It requires no ground truth and is therefore measured per person on all 34 images, but it is defined only for methods that output meshes and not for those that output point clouds.

\paragraph{Source view.}
Each result is rendered from its own source camera, and the silhouettes of the people and, on HOI-M3, of the objects are compared with the corresponding masks of the photograph.
A person or object for which a method returns nothing has an IoU of zero.

\begin{figure*}[t]
\centering
\includegraphics[width=\linewidth]{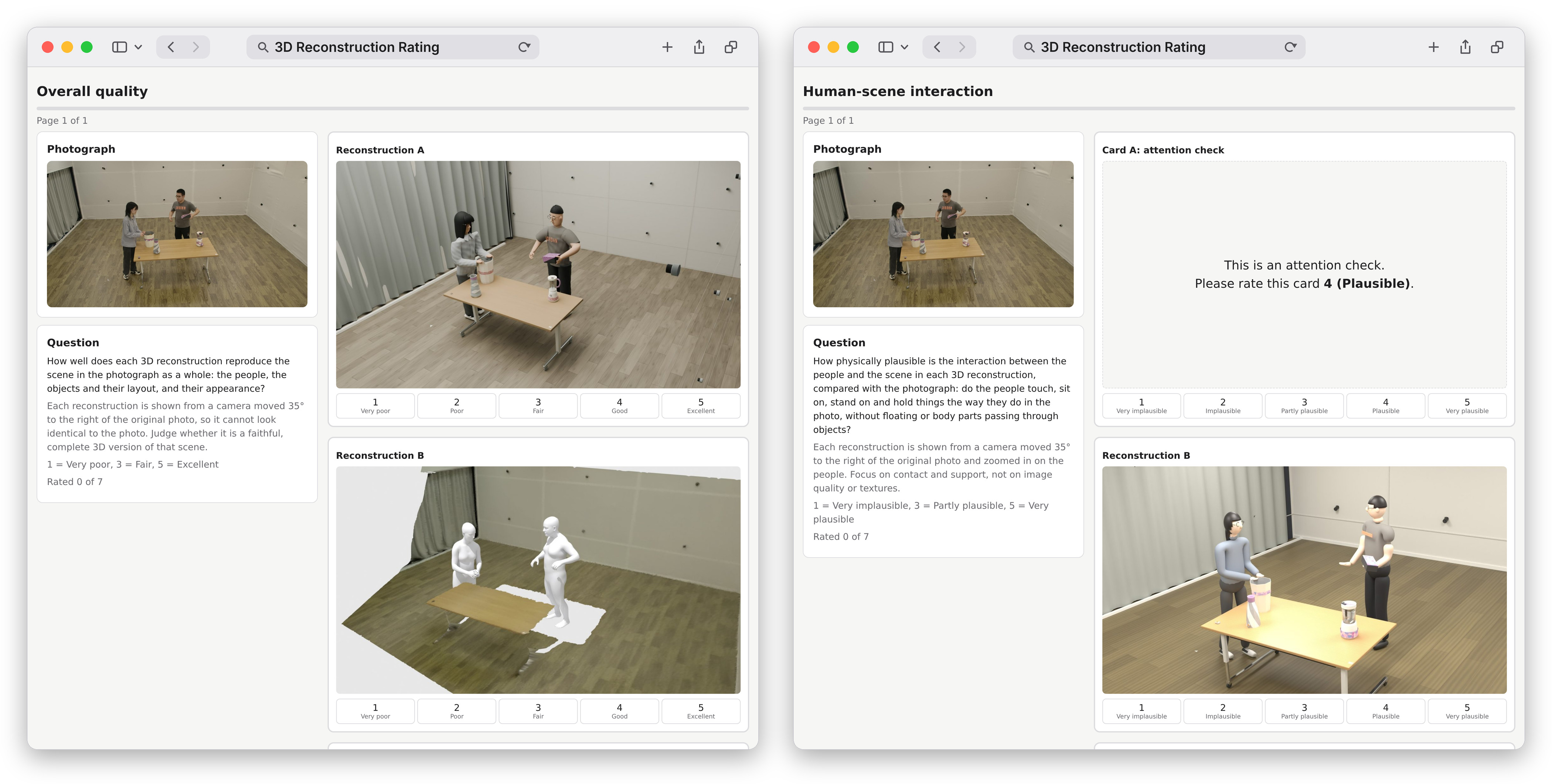}
\caption{\textbf{The rating page.} For every image, a rater sees the photograph, the question, and one card per reconstruction, named by a letter and in random order, each with the five-point scale; the page continues with the remaining cards. Left: the question on the overall quality. Right: the question on the interaction, for which the views are zoomed in on the people; the first card of this page is one of the attention checks. Both windows show a page built for this figure from one image; in the study, each question had one page per image.}
\label{fig:supp-rating}
\end{figure*}

\paragraph{Ratings.}
For every image, the six results are shown together next to the photograph, without the names of the methods and in a random order (\cref{fig:supp-rating}).
The first question asks how well each reconstruction reproduces the scene in the photograph as a whole, that is, the people, the objects and their layout, and their appearance, on a scale from very poor~(1) to excellent~(5).
For this question, each result is rendered from a camera moved 35$^\circ$ to the right of the source camera around the people.
The second question asks how physically plausible the interaction between the people and the scene is compared with the photograph, that is, whether the people touch, sit on, stand on, and hold things as they do in the photograph, without floating and without body parts passing through objects, on a scale from very implausible~(1) to very plausible~(5).
For this question, the same view is zoomed in on the people.
All views keep the intrinsics of the source camera and its distance to the people and are rendered with the same settings for every method.
The scenes of \methodname and of the agents are rendered with their own materials and lights.
For PhySIC and GRAFT, the predicted point map is meshed and coloured by the photograph, and the bodies are shown in a uniform material.
A wall or ceiling that blocks the view of the people is hidden.

The human raters, 30 in total, were recruited on a crowdsourcing platform, and each of them rated all 34 images on both questions, so that the mean rating of a method on one question rests on 300 ratings for PROX, 330 for HOI-M3, and 390 for the in-the-wild photographs.
Each question contained two attention checks; a rater who failed one would have been excluded by a rule fixed before the study, and none did.
The VLM judge answers the same two questions on the same images.

\paragraph{Qualitative comparison.}
In the close-ups of \mainref{fig:comparison} of the main paper, objects that block the camera are hidden.
HolisticMesh is omitted from that figure because it returns no result on the in-the-wild photograph; \cref{fig:supp-holisticmesh} shows its result on the PROX frame.

\section{Additional Quantitative Results}
\label{app:results}
\begin{table}[t]
\centering
\resizebox{\columnwidth}{!}{%
\begin{tabular}{clccccccc}
\toprule
 &  & \multicolumn{3}{c}{\textbf{Interaction}} & \multicolumn{2}{c}{\textbf{Geometry}} & \multicolumn{2}{c}{\textbf{Source view}} \\
\cmidrule(lr){3-5} \cmidrule(lr){6-7} \cmidrule(lr){8-9}
\textbf{Data} & \textbf{Method} & F1\,$\uparrow$ & F1$_\text{h}$\,$\uparrow$ & Pen.\,(cm)\,$\downarrow$ & PA-MPJPE\,(mm)\,$\downarrow$ & CD-o\,(cm)\,$\downarrow$ & IoU$_\text{p}$\,$\uparrow$ & IoU$_\text{o}$\,$\uparrow$ \\
\midrule
\multirow{2}{*}{PROX} & HolisticMesh~\citep{weng2021holistic} & 0.09 & 0.19 & 0.0 & 67.0 & -- & 0.21 & -- \\
 & \methodname (ours) & 0.44 & 0.52 & 1.3 & 47.1 & -- & 0.79 & -- \\
\midrule
\multirow{2}{*}{HOI-M3} & HolisticMesh~\citep{weng2021holistic} & 0.06 & 0.09 & 0.0 & 61.6 & -- & 0.50 & 0.00 \\
 & \methodname (ours) & 0.66 & 0.72 & 0.8 & 34.6 & 9.8 & 0.83 & 0.78 \\
\bottomrule
\end{tabular}
}
\caption{\textbf{HolisticMesh on PROX and HOI-M3.} The measures of \mainref{tab:comparison} of the main paper for HolisticMesh, which took no part in the rating studies. The rows of \methodname repeat that table for reference. HolisticMesh returns no result on 2 of the 11 HOI-M3 images.}
\label{tab:supp-holisticmesh}
\end{table}
\begin{table}[t]
\centering
\resizebox{\columnwidth}{!}{%
\begin{tabular}{lcccccc}
\toprule
 & \multicolumn{1}{c}{\textbf{Interaction}} & \multicolumn{1}{c}{\textbf{Source view}} & \multicolumn{2}{c}{\textbf{Human (1--5)}} & \multicolumn{2}{c}{\textbf{VLM (1--5)}} \\
\cmidrule(lr){2-2} \cmidrule(lr){3-3} \cmidrule(lr){4-5} \cmidrule(lr){6-7}
\textbf{Method} & Pen.\,(cm)\,$\downarrow$ & IoU$_\text{p}$\,$\uparrow$ & Overall\,$\uparrow$ & Inter.\,$\uparrow$ & Overall\,$\uparrow$ & Inter.\,$\uparrow$ \\
\midrule
PhySIC~\citep{ym2025physic} & -- & \textbf{0.70} & 1.29 & 1.81 & 2.00 & 2.26 \\
GRAFT~\citep{ym2026graft} & -- & 0.67 & \textbf{1.35} & \textbf{1.99} & \textbf{2.04} & \textbf{2.47} \\
\cmidrule(l){1-7}
GPT6-Astra-high & 1.9 & 0.64 & 2.79 & 2.83 & 2.56 & 2.69 \\
Opus~5.5-high & 4.1 & 0.72 & 2.74 & 3.21 & 2.69 & 2.85 \\
VIGA~\citep{yin2026viga} & 8.1 & 0.42 & 2.96 & 3.34 & 2.72 & 2.82 \\
\methodname (ours) & \textbf{0.8} & \textbf{0.80} & \textbf{4.73} & \textbf{4.58} & \textbf{3.74} & \textbf{4.01} \\
\bottomrule
\end{tabular}
}
\caption{\textbf{In-the-wild photographs.} Without ground truth, we report the penetration, the agreement with the source view, and the ratings on the 13 photographs. Bold marks the best result among the geometry-based and among the agentic methods.}
\label{tab:supp-wild}
\end{table}

\subsection{HolisticMesh}
\label{app:baselines}
\begin{figure}[t]
\centering
\includegraphics[width=\linewidth]{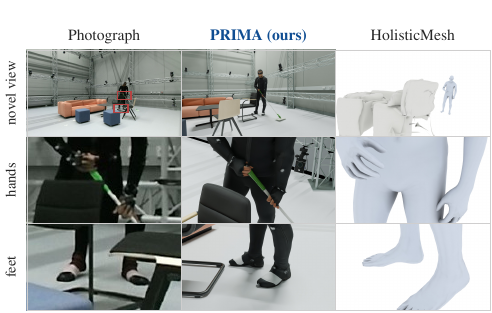}
\caption{\textbf{HolisticMesh on the PROX frame of \mainref{fig:comparison} of the main paper.} The views of that figure: a camera moved 35$^\circ$ around the scene, and close-ups of the hands and the feet (red boxes).}
\label{fig:supp-holisticmesh}
\end{figure}
\Cref{tab:supp-holisticmesh} reports HolisticMesh~\citep{weng2021holistic}, the third geometry-based baseline of \mainref{sec:setup} of the main paper, on the two datasets with ground truth.
Its contact F1 over the whole body stays below 0.1, its pose error is above 60\,mm, and its silhouettes agree less with the photograph than those of any other method.
Its penetration is zero for most people because their bodies do not touch the scene that it reconstructs.
On the in-the-wild photographs, it returns a result on 7 of 13; on these, its silhouette IoU of the people is 0.29 and its penetration 3.8\,cm.
\Cref{fig:supp-holisticmesh} shows its result on the PROX frame of \mainref{fig:comparison} of the main paper: the objects are untextured meshes of the detected classes, the body stands apart from them, and the mop is not reconstructed.

\subsection{In-the-Wild Photographs}
\label{app:wild}
Since the 13 in-the-wild photographs have no ground truth, \cref{tab:supp-wild} reports the measures that require none.
\methodname has the shallowest penetration and the best silhouette agreement, and the VLM judge rates it about one point above the best baseline on both questions.
It is also the only one of the six methods for which no body lies more than 3\,cm below the floor of its own scene.
The advantage observed on the two datasets is also observed on these photographs.

\begin{figure*}[t]
\centering
\setlength{\tabcolsep}{1pt}
\begin{tabular}{ccc}
\includegraphics[width=.329\textwidth]{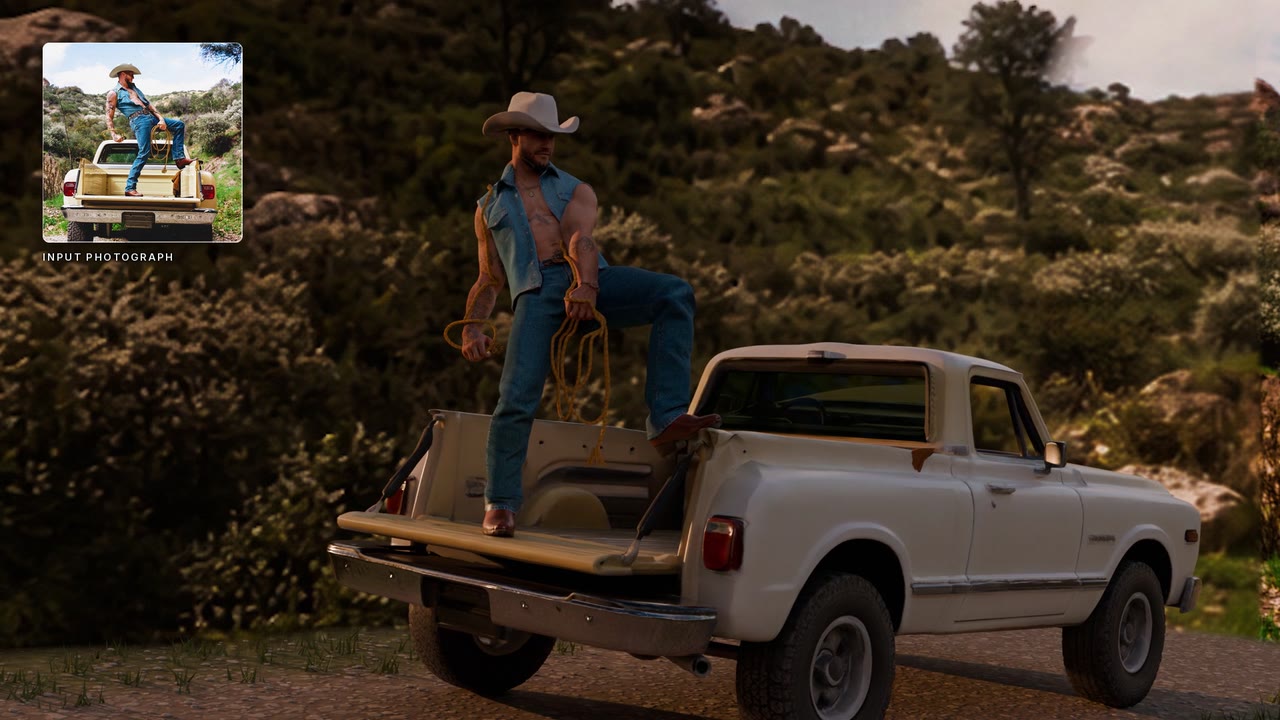} &
\includegraphics[width=.329\textwidth]{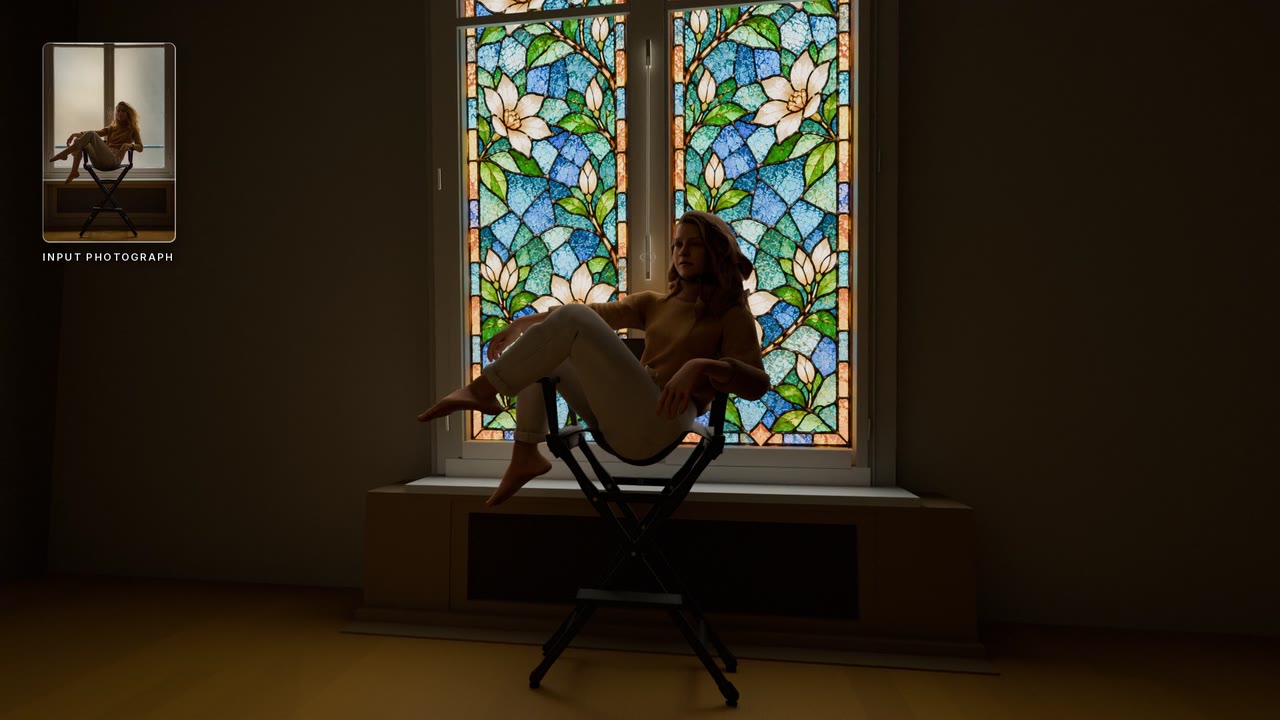} &
\includegraphics[width=.329\textwidth]{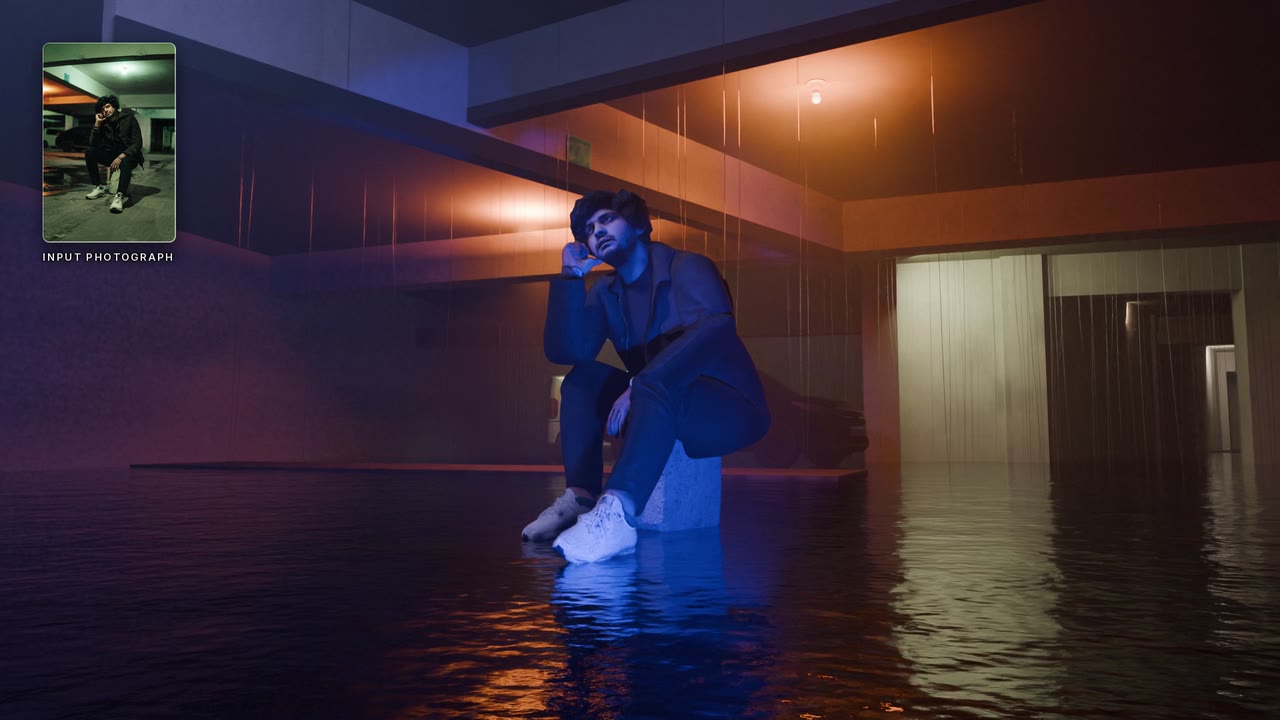} \\[-1pt]
\includegraphics[width=.329\textwidth]{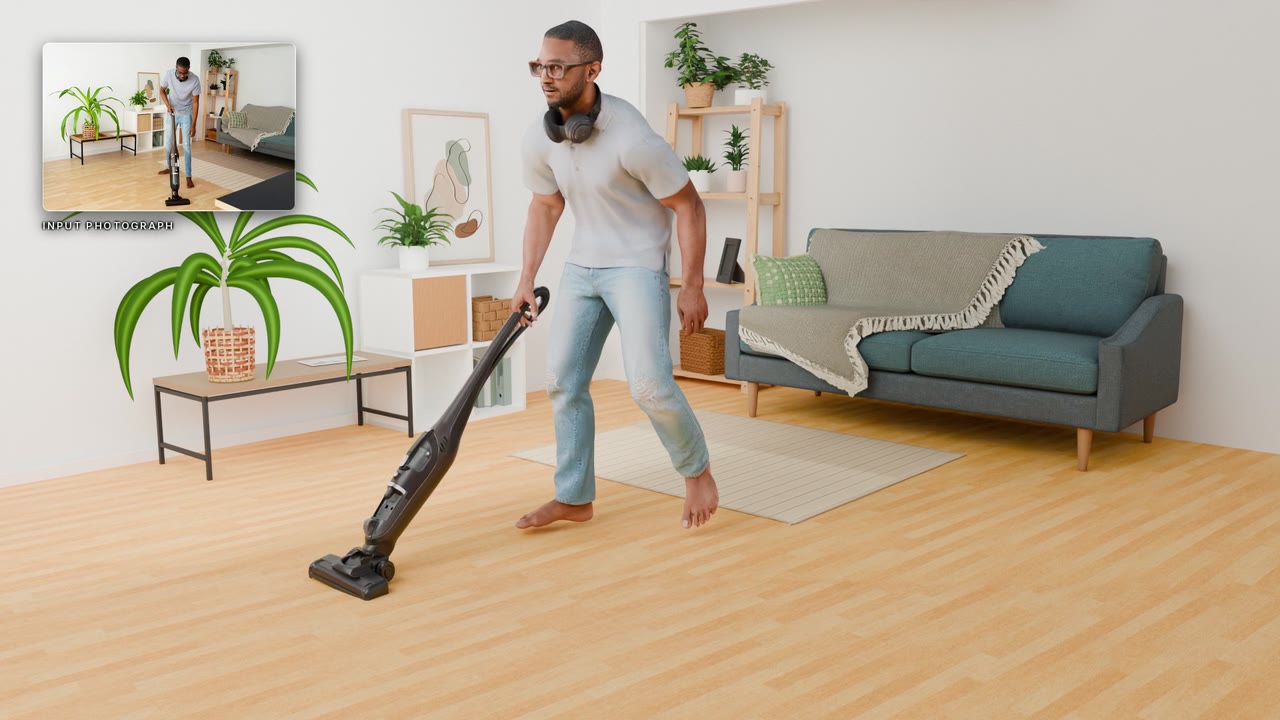} &
\includegraphics[width=.329\textwidth]{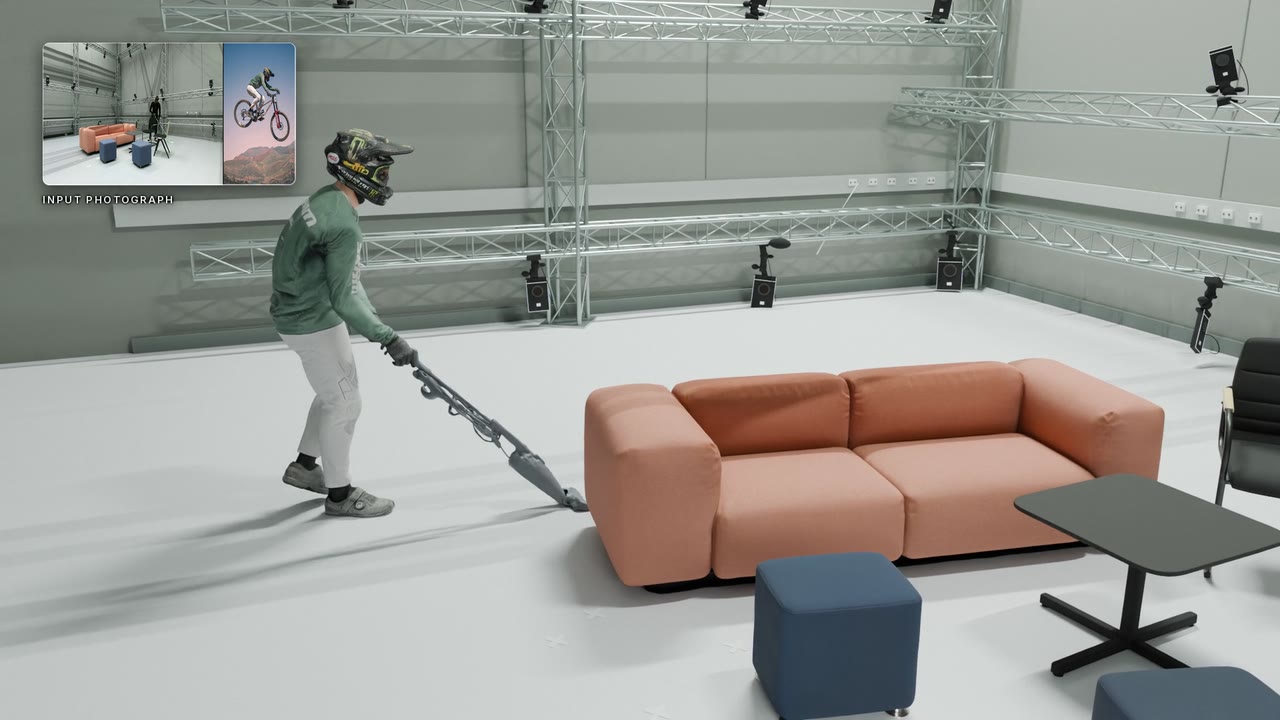} &
\includegraphics[width=.329\textwidth]{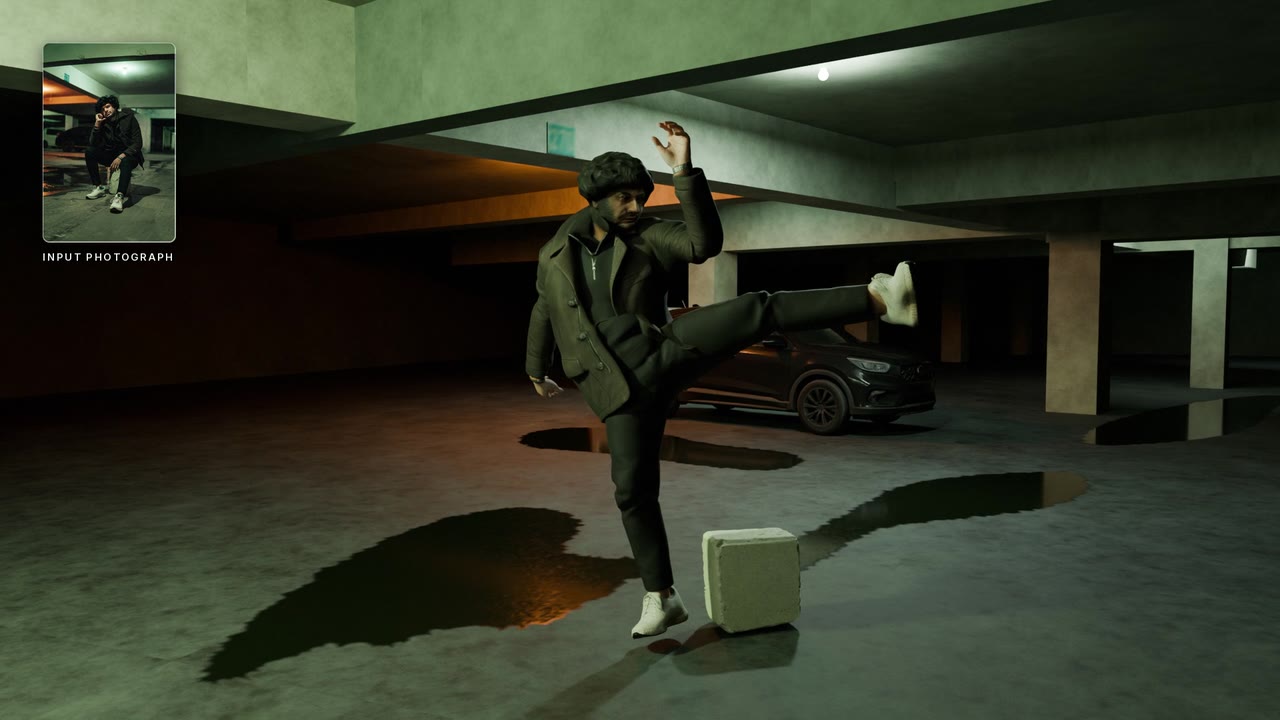}
\end{tabular}
\caption{\textbf{Editing and animation of reconstructed scenes.} Frames of the supplementary video; the input photographs are shown in the top-left corners. Top: three reconstructions after an edit of their lights, materials, or surroundings. Bottom: reconstructed people driven by motion sequences.}
\label{fig:supp-applications}
\end{figure*}

\subsection{Runtime}
\label{app:runtime}
\begin{table}[t]
\centering
\small
\begin{tabular}{lcc}
\toprule
\textbf{Method} & \textbf{Time (min)} & \textbf{Results} \\
\midrule
PhySIC~\citep{ym2025physic} & 2.3 & 34 \\
GRAFT~\citep{ym2026graft} & $\approx$\,2$^\ddagger$ & 34 \\
HolisticMesh~\citep{weng2021holistic} & 3.1 & 26 \\
\midrule
GPT6-Astra-high & 12.5 & 34 \\
Opus~5.5-high & 17.1 & 34 \\
VIGA~\citep{yin2026viga} & 113.6 & 34 \\
\methodname (ours) & 292.5 & 34 \\
\bottomrule
\end{tabular}
\caption{\textbf{Runtime.} Median wall-clock time per image, without waiting time for compute, over the images for which a method returns a result, and the number of these images among the 34. $^\ddagger$About one second for the reconstruction itself; the remainder is the removal of the people from the image, a step shared with PhySIC. HolisticMesh~\cite{weng2021holistic} failed on 8 images.}
\label{tab:supp-runtime}
\end{table}
\Cref{tab:supp-runtime} lists the time that each method takes per image.
\methodname is an offline system that runs without supervision, and it invests its time in refinement: of the median 4.9 hours of a run, about one hour builds the initial scene, and the remainder goes to refinement, in which every candidate scene is rendered from new viewpoints, measured, and reviewed before the next edit.
This time is bounded by a budget that is fixed in advance and is the same for every image (\cref{app:implementation}), and it is what turns the initial scene into the delivered one: the share of relations that pass the geometric test rises from 24\% to 95\% (\mainref{sec:ablation}).
The general agents take a median of 13 and 17 minutes, and the geometry-based methods a few minutes.

\section{Additional Qualitative Results}
\label{app:qualitative}

\paragraph{Editing and animation.}
Because a delivered scene consists of a room, a separate mesh for every object, and a textured body registered to \smplx for every person, it can be edited and animated like an authored 3D scene (\mainref{sec:editing}).
\Cref{fig:supp-applications} shows frames of the supplementary video for six such cases, three in which the lights, the materials, or the surroundings of a reconstruction are changed, and three in which a reconstructed person is driven by a motion sequence.
In all of them, the people are those reconstructed from the photographs shown in the corners.

\begin{figure}[p]
\centering
\includegraphics[width=\textwidth]{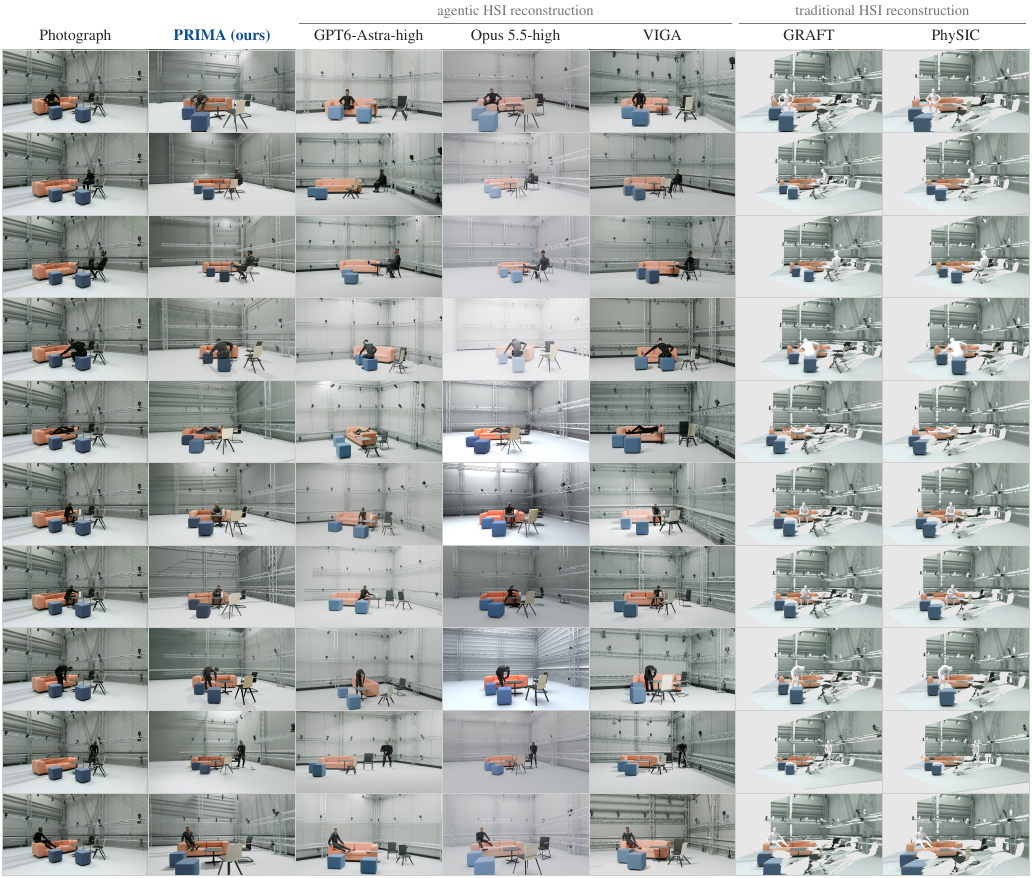}
\caption{\textbf{The six rated methods on the 10 PROX frames.} Each row shows the photograph and the result of each of the six rated methods from a camera moved 35$^\circ$ to the right of the source camera.}
\label{fig:supp-prox}
\end{figure}

\begin{figure}[p]
\centering
\includegraphics[width=\textwidth]{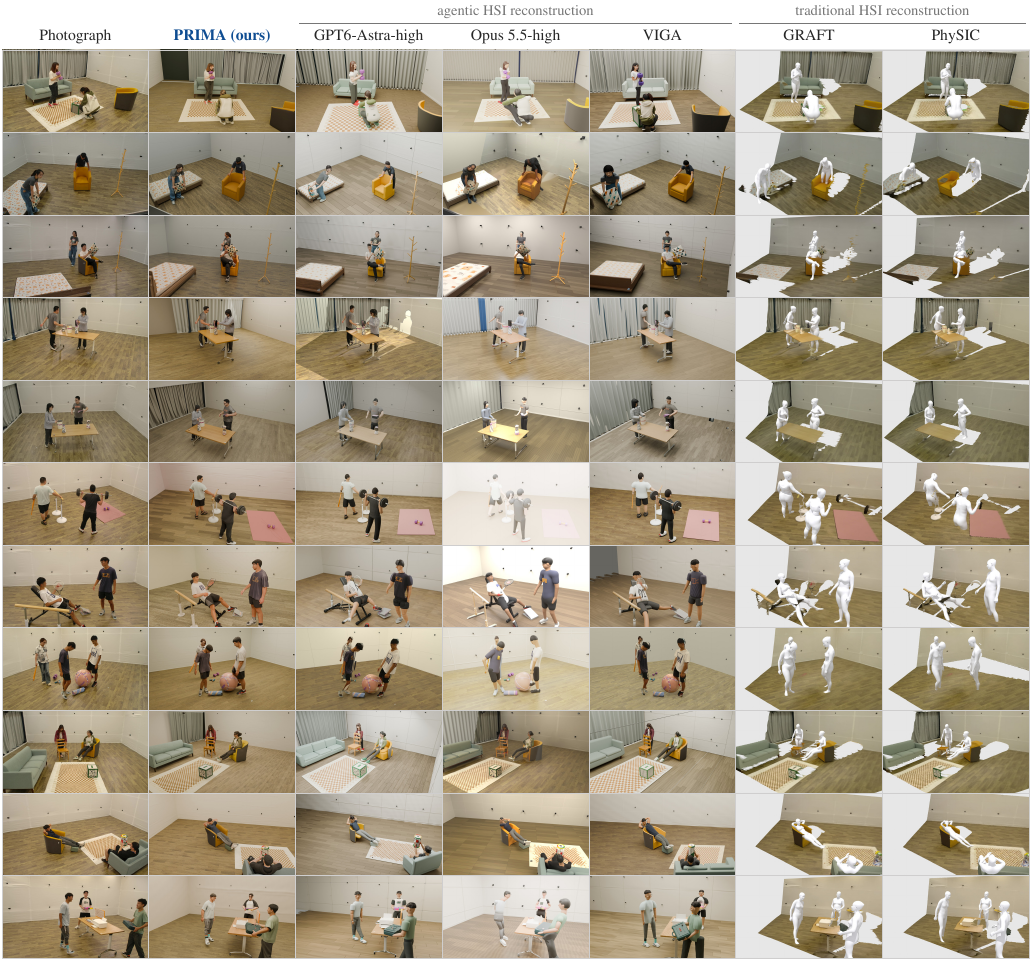}
\caption{\textbf{The six rated methods on the 11 HOI-M3 frames.} Views as in \cref{fig:supp-prox}.}
\label{fig:supp-hoim3}
\end{figure}

\begin{figure}[p]
\centering
\includegraphics[width=\textwidth]{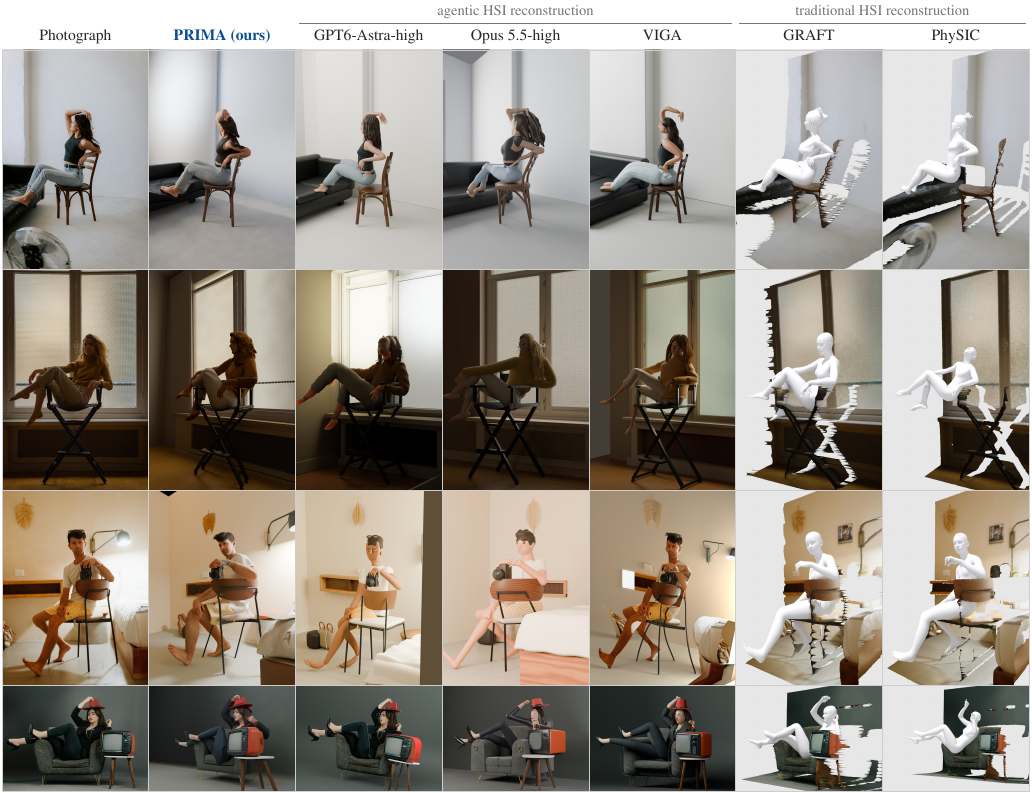}
\caption{\textbf{The six rated methods on the in-the-wild photographs (1 of 3).} Views as in \cref{fig:supp-prox}.}
\label{fig:supp-wild-1}
\end{figure}

\begin{figure}[p]
\centering
\includegraphics[width=\textwidth]{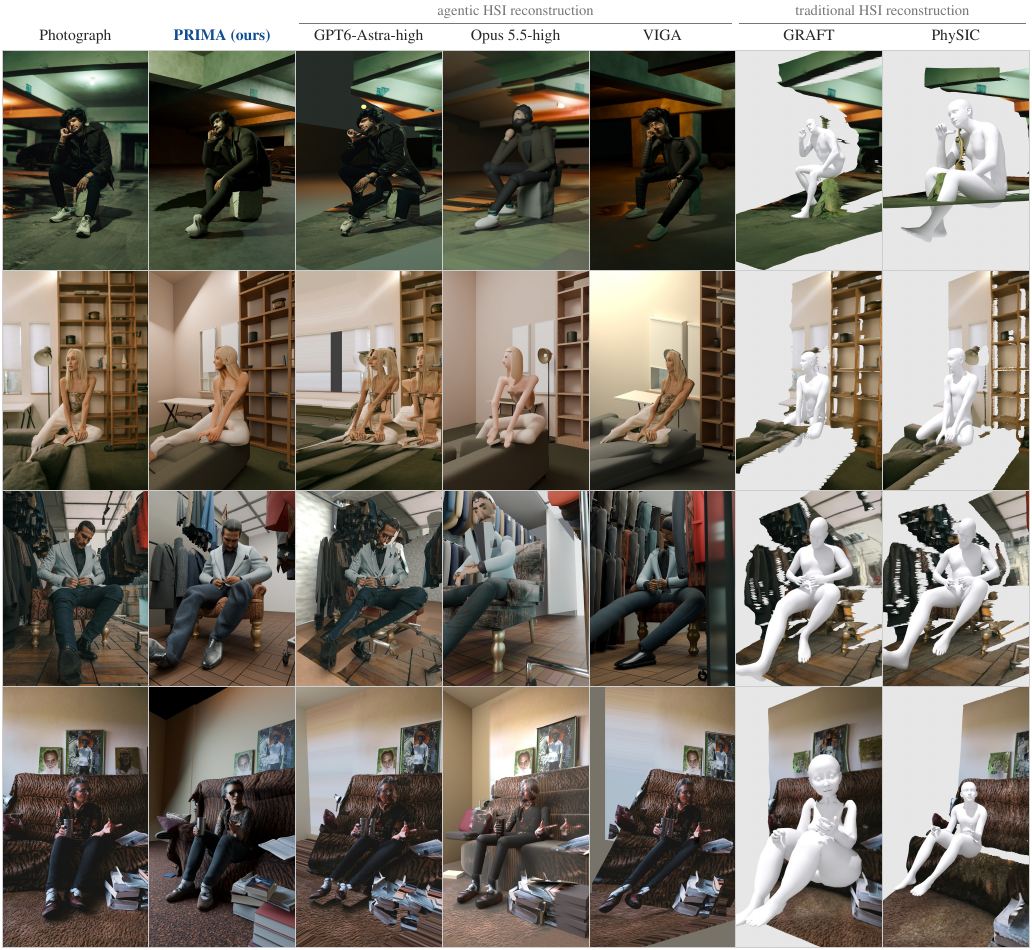}
\caption{\textbf{The six rated methods on the in-the-wild photographs (2 of 3).} Views as in \cref{fig:supp-prox}.}
\label{fig:supp-wild-2}
\end{figure}

\begin{figure}[p]
\centering
\includegraphics[width=\textwidth]{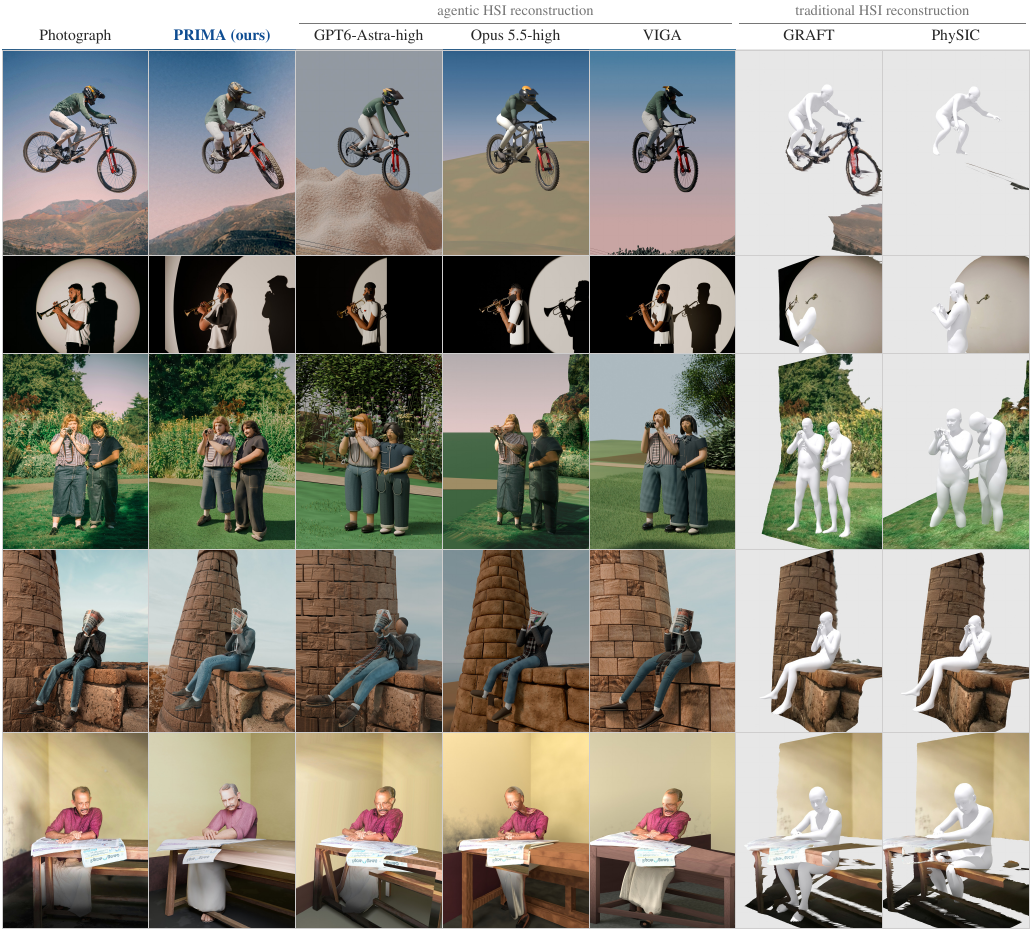}
\caption{\textbf{The six rated methods on the in-the-wild photographs (3 of 3).} Views as in \cref{fig:supp-prox}.}
\label{fig:supp-wild-3}
\end{figure}

\paragraph{All evaluation images.}
\Cref{fig:supp-prox,fig:supp-hoim3,fig:supp-wild-1,fig:supp-wild-2,fig:supp-wild-3} show the results of all six rated methods on all 34 evaluation images, without selection.
Each result is seen from the camera moved 35$^\circ$ to the right, which is the view that the raters judged for the first question (\cref{app:evaluation}).
The pattern of \mainref{fig:comparison} of the main paper recurs in most rows.
The geometry-based methods return an untextured body on a surface that is lifted from the photograph and tears apart once the camera moves.
The agents build complete scenes, but their people are mostly simplified figures placed near their objects.
\methodname reconstructs textured, registered people in contact with objects.

\clearpage
\onecolumn

\end{document}